\documentclass{article}
\usepackage[T1]{fontenc}
\usepackage[utf8]{inputenc}
\usepackage{microtype}
\usepackage{graphicx}
\usepackage{subcaption}
\usepackage{booktabs}
\usepackage{placeins}

\usepackage{xcolor}

\usepackage{hyperref}

\usepackage[preprint]{icml2027}

\usepackage{amsmath}
\usepackage{amssymb}
\usepackage{mathtools}
\usepackage{amsthm}

\usepackage[capitalize,noabbrev]{cleveref}

\theoremstyle{plain}

\theoremstyle{definition}

\theoremstyle{remark}

\icmltitlerunning{Web-VLA: Pretraining Generalist VLA Models on In-the-Wild Internet Videos}

\begin{document}

\twocolumn[{%
\icmltitle{Web-VLA: Pretraining Generalist Vision-Language-Action Models on In-the-Wild Internet Videos}
\icmlsetsymbol{equal}{*}
\icmlsetsymbol{pl}{$\dagger$}
\icmlsetsymbol{corr}{$\ddagger$}

\begin{icmlauthorlist}
\icmlauthor{Feng Jiang}{equal,pku,bytedance}
\icmlauthor{YuAn Wang}{equal,corr,bytedance}
\icmlauthor{Yuntian Wang}{equal,bytedance}
\icmlauthor{Yue Zhang}{bytedance}
\icmlauthor{Shawn Xie}{pku}
\icmlauthor{Yu Sun}{pl,bytedance}
\icmlauthor{Yifan Xie}{bytedance}
\icmlauthor{Qian Li}{bytedance}
\icmlauthor{Ruijun Zhang}{bytedance}
\icmlauthor{Siyuan Ma}{bytedance}
\icmlauthor{Xueyu Song}{bytedance}
\icmlauthor{Yunpeng Mei}{bytedance}
\icmlauthor{Yuanqi Yao}{bytedance}
\icmlauthor{Jasper Lu}{pku}
\icmlauthor{Zhenhao Shen}{pku}
\icmlauthor{Haocheng Wang}{ucb}
\icmlauthor{Jinzhong Gu}{ucb}
\icmlauthor{Jiaqi Liang}{pku}
\icmlauthor{Ruihai Wu}{corr,ucb}
\end{icmlauthorlist}

\icmlaffiliation{pku}{Peking University}
\icmlaffiliation{bytedance}{ByteDance}
\icmlaffiliation{ucb}{University of California, Berkeley}

\icmlcorrespondingauthor{YuAn Wang}{wyayuanwang@126.com}
\icmlcorrespondingauthor{Ruihai Wu}{ruihai@berkeley.edu}
\vskip 0.10in
\begin{minipage}{\textwidth}
\centering
\includegraphics[width=\textwidth]{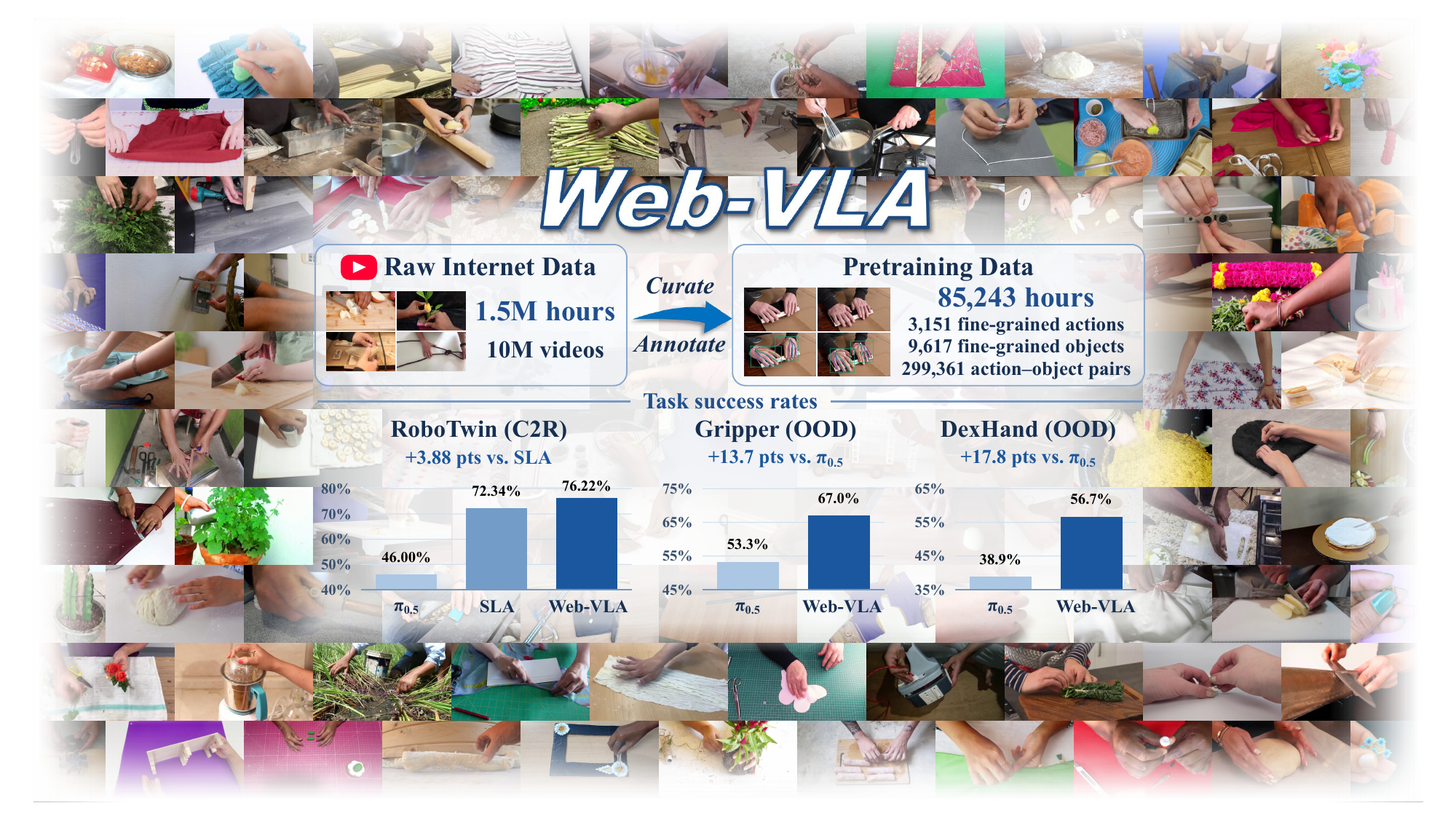}
\captionof{figure}{Overview of Web-VLA. Leveraging in-the-wild Internet manipulation videos rich in third-person viewpoints as the primary data source for explicit VLA action pretraining, followed by heterogeneous multi-domain mid-training and agent-guided recursive self-improvement post-training, Web-VLA achieves strong out-of-distribution generalization across simulation and real-world robotic platforms, including tabletop bimanual grippers and multi-fingered dexterous hands.}
\label{fig:teaser}
\end{minipage}
\vskip 0.12in
}]
\printAffiliationsAndNotice{\textsuperscript{*}Equal contribution. \textsuperscript{$\dagger$}Project lead. \textsuperscript{$\ddagger$}Corresponding author.}

\begin{abstract}

The generalization capability of generalist Vision-Language-Action (VLA) models remains bottlenecked by the scale and diversity of manipulation data: data sources closely aligned with robot embodiments and viewpoints---such as teleoperation, handheld collection interfaces, and dedicated egocentric recordings---facilitate domain alignment but remain constrained by collection cost and scene coverage, whereas open Internet videos offer abundant objects, environments, and skills yet consist predominantly of uncontrolled third-person footage, making reliable action supervision extraction as well as cross-viewpoint and cross-embodiment transfer substantially more challenging. To this end, we present Web-VLA, systematically investigating whether in-the-wild Internet videos rich in third-person viewpoints can provide effective and complementary supervision for VLA action pretraining. We develop an automated curation pipeline tailored for in-the-wild Internet videos that integrates coarse-to-fine manipulation clip extraction, 3D hand motion estimation, quality filtering, and distribution resampling to distill 85K hours of pretraining data with explicit action supervision from 1.5M hours of raw footage. Operating within a unified state-action space, Web-VLA adopts a three-stage training paradigm: action pretraining on the 85K-hour Internet corpus, heterogeneous mid-training on open-source egocentric human, real-robot, and simulation trajectories to bridge toward physical robot control, and downstream adaptation via agent-guided recursive self-improvement (RSI) that iteratively optimizes multi-source fine-tuning mixtures from task feedback. Ablation studies reveal that even on top of large-scale egocentric human and robot data, Internet pretraining dominated by third-person videos yields substantial additional performance gains, demonstrating its complementary value across pronounced domain gaps. Ultimately, Web-VLA achieves a 76.22\% mean success rate on RoboTwin 2.0 C2R---ranking first among evaluated VLA methods---and consistently outperforms $\pi_{0.5}$ in real-world out-of-distribution evaluations across tabletop robotic arm and dexterous hand platforms. Our project page is available at \href{https://fffstrong.github.io/Web-VLA/}{https://fffstrong.github.io/Web-VLA/}.

\end{abstract}
\section{Introduction}
Training generalist Vision-Language-Action (VLA) models capable of generalizing across diverse objects, environments, and tasks relies heavily on large-scale, diverse manipulation data. Existing approaches typically prioritize data sources that closely match target robot embodiments and viewpoints, progressing from real-robot teleoperation and handheld collection interfaces such as UMI~\citep{chi2024umi} to curated egocentric human video collections such as EgoMimic~\citep{kareer2024egomimic} and EgoScale~\citep{zheng2026egoscale}. While such robot-aligned data helps narrow the domain gap, its acquisition remains constrained by hardware deployment, human labor, and curated environments, making it difficult to adequately cover long-tail objects and open-world physical interactions.

By contrast, instructional, repair, and everyday activity videos on the Internet span a vast spectrum of objects, scenes, and manipulation skills, with a substantial portion captured from third-person viewpoints. Yet whether such videos can provide explicit action supervision that complements egocentric human and robot data for VLA pretraining remains largely underexplored: prior efforts either leverage general Internet data primarily to enhance vision-language understanding, as in JoyAI-RA 0.1~\citep{zhang2026joyai}, or, like Open-HumanWAM~\citep{ma2026openhumanwam}, still focus predominantly on egocentric human videos from the Internet, leaving abundant third-person manipulation footage in the wild underutilized. Because in-the-wild Internet videos are uncontrolled, unlabeled, and heavily interspersed with handless or non-manipulative segments, pursuing this direction requires answering two fundamental questions: first, whether reliable 3D action supervision can be extracted at scale from such videos and transferred across viewpoints and embodiments; and second, even if such transfer is feasible, whether incorporating these Internet videos still yields additional generalization gains on top of large-scale egocentric human and robot manipulation data.

To address these questions, we present Web-VLA (Figure~\ref{fig:teaser}), systematically validating in-the-wild Internet videos as a primary data source for VLA action pretraining. Our findings are twofold: first, an automated curation pipeline can distill large-scale, reliably annotated manipulation data from raw footage, enabling the model to acquire transferable hand-object interaction priors from predominantly third-person videos despite substantial viewpoint and embodiment gaps; second, even when combined with large-scale egocentric human and robot datasets, Internet action pretraining continues to deliver clear generalization gains, underscoring the complementary value of open-world diversity across pronounced domain gaps.

To extract reliable action supervision at scale from noisy in-the-wild videos, Web-VLA introduces a coarse-to-fine three-phase data curation pipeline (Section~\ref{sec:preprocess}). First, starting from 1.5M hours of videos collected following the HowTo100M~\citep{howto100m} pre-filtering protocol, we perform \textbf{coarse-grained manipulation clip extraction} via shot boundary detection and sliding-window interaction filtering to discard redundant segments without valid hand-object interaction. Second, we conduct parallel \textbf{event-level fine segmentation and 3D reconstruction} on candidate clips: a semantic branch first performs coarse temporal action localization and then employs Gemini 2.5 Pro~\citep{comanici2025gemini25} for boundary refinement and structured annotation to obtain event-level clips, while a 3D reconstruction branch recovers 3D hand poses and per-frame camera trajectories. Third, \textbf{quality filtering and distribution resampling} apply clip-level rejection and frame-level masking to remove degraded trajectories, followed by joint semantic clustering and manipulation taxonomy resampling to balance the long-tail distribution, distilling 85K hours of manipulation data rich in third-person viewpoints. Built upon this corpus, following VITRA~\citep{vitra}, Web-VLA uses a unified state-action space to sequentially undergo Internet action pretraining, heterogeneous mid-training, and agent-guided post-training via Astra, which automatically optimizes multi-source data mixtures.

On the RoboTwin 2.0~\citep{robotwin2} Clean-to-Random (C2R) benchmark, Web-VLA attains a 76.22\% mean success rate, outperforming $\pi_{0.5}$~\citep{pi05} and SLA~\citep{sla} to rank first among evaluated VLA methods. Moreover, in real-world out-of-distribution (OOD) evaluations across tabletop arm and dexterous hand platforms, a single Web-VLA policy consistently exceeds $\pi_{0.5}$ in mean success rate, showing strong generalization.

\section{Related Work}
\label{sec:related_work}

\paragraph{Vision-Language-Action Foundation Models.}
Early generalist VLA models such as RT-2~\citep{brohan2023rt2} and OpenVLA~\citep{kim24openvla} discretize continuous actions into autoregressive tokens, incurring quantization error and decoding latency. Building on diffusion policies~\citep{chi2023diffusionpolicy}, recent foundation models couple vision-language or world-model backbones with flow-matching or Diffusion Transformer (DiT) action experts across multi-embodiment robot and simulation data, including $\pi_0$~\citep{black2024pi0}, $\pi_{0.5}$~\citep{pi05}, GR00T N1~\citep{bjorck2025gr00t}, JoyAI-RA 0.1~\citep{zhang2026joyai}, SLA~\citep{sla}, Qwen-RobotManip~\citep{yuan2026qwenrobotmanip}, and Galaxea G0.7~\citep{yuan2026g07}. Yet scaling solely via robot teleoperation and simulation remains bottlenecked by collection costs and sim-to-real fidelity gaps, limiting open-world coverage.

\paragraph{Learning Robot Skills from Human Manipulation Data.}
To bypass physical robot bottlenecks, recent research follows two main paths. \textit{(i) Implicit latent-action methods} such as LAPA~\citep{ye2025latent}, UniVLA~\citep{bu2025univla}, and LAPT-Scale~\citep{xiang2026laptscale} infer latent actions from frame transitions, while GeoLAM~\citep{xie2026geolam} adds 4D geometric priors and JoyAI-RA 0.5~\citep{joyai2026dual} aligns latent with explicit actions; although free of 3D pose labels, they lack explicit 3D physical control semantics. \textit{(ii) Explicit action-supervision methods} progressively decouple data collection from robot hardware: portable handheld and wearable interfaces such as UMI~\citep{chi2024umi}, DexUMI~\citep{xu2025dexumi}, and FastUMI-100K~\citep{liu2025fastumi100k} capture robot-aligned demonstrations without physical robots, while a surge of recent works removes collection hardware altogether to pretrain VLAs on 3D hand trajectories and intention priors from egocentric human videos---evolving from EgoMimic~\citep{kareer2024egomimic}, EgoVLA~\citep{yang2025egovla}, and VITRA~\citep{vitra} to 10K-hour-scale pretraining in EgoScale~\citep{zheng2026egoscale}, Awaken-HI~\citep{engineai2026awakenhi}, and MoT-HRA~\citep{xie2026mothra}. Still, both portable interfaces and curated egocentric datasets remain bounded by dedicated recording labor and controlled scenes, limiting open-world long-tail coverage.\looseness=-1

\paragraph{In-the-Wild Internet Videos for Embodied Pretraining.}
To break this ceiling, recent studies turn to zero-collection-cost open Internet videos~\citep{howto100m}: RoboTok~\citep{qian2026robotok} retrieves Internet demonstrations for dexterous learning; HumanNet~\citep{deng2026humannet}, ZEGO~\citep{pan2026zego}, Open-HumanWAM~\citep{ma2026openhumanwam}, and EgoStudy~\citep{yuan2026egostudy} curate large-scale Internet human corpora for embodied pretraining; and EgoMirror~\citep{fan2026egomirror} and EgoInfinity~\citep{wang2026egoinfinity} bridge human-robot gaps via robot-view synthesis or 4D kinematic retargeting. However, prior Internet pretraining either discards third-person footage to retain only small egocentric subsets, or relies on multi-stage synthesis and retargeting prone to visual artifacts and cascading errors. In contrast, Web-VLA directly harnesses third-person-rich wild videos for explicit VLA action pretraining without view synthesis or retargeting, avoiding cascading errors while validating cross-viewpoint, cross-embodiment transferability and complementary gains atop large-scale egocentric and robot data.
\section{Web-Scale Action Data Curation}
\subsection{Coarse-to-Fine Internet Video Curation Pipeline}
\label{sec:preprocess}
\begin{figure*}[!t]
\centering
\includegraphics[width=\textwidth]{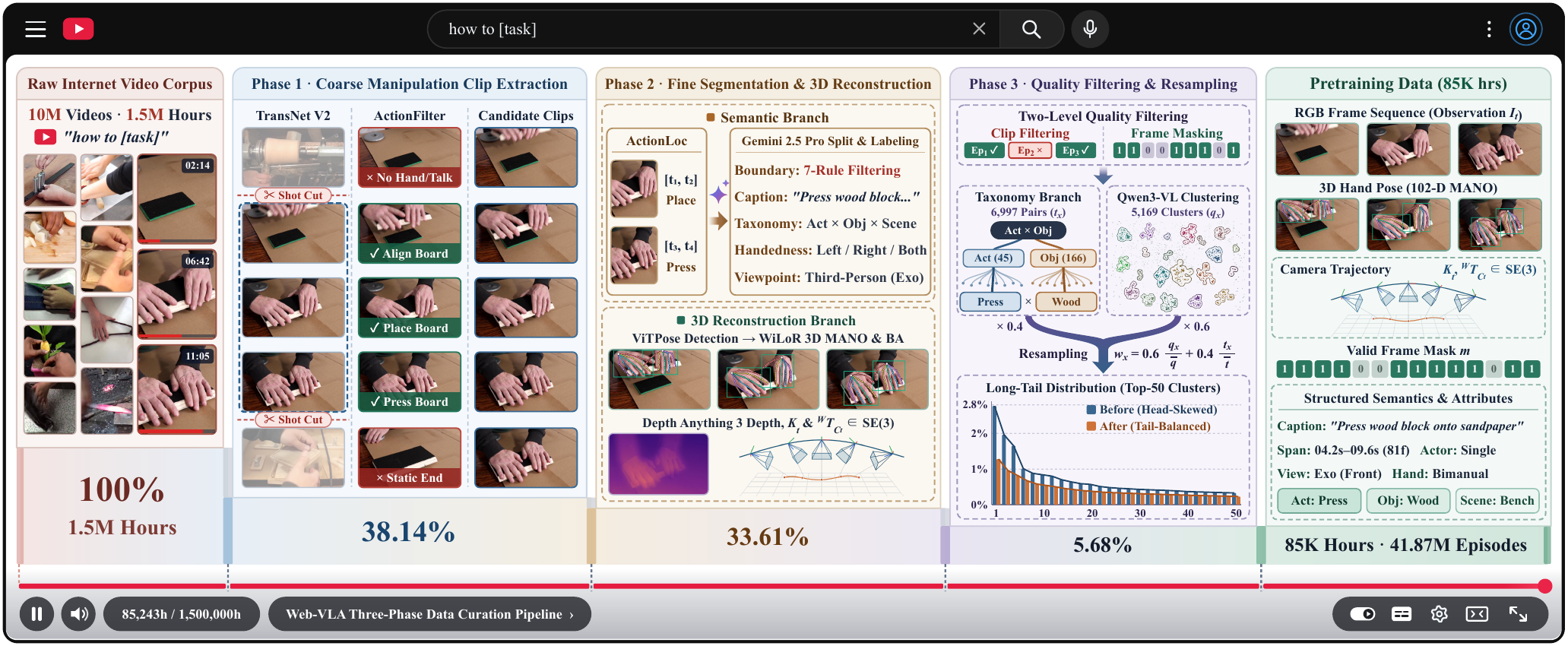}
\caption{Automated Internet video data preprocessing pipeline of Web-VLA. Starting from 1.5M hours of raw in-the-wild Internet videos, the pipeline sequentially performs coarse-grained manipulation clip extraction, event-level fine segmentation and 3D reconstruction, and quality filtering with distribution resampling, distilling an 85K-hour high-quality manipulation dataset rich in third-person viewpoints.}
\label{fig:data_pipeline}
\end{figure*}

Following the HowTo100M~\citep{howto100m} pre-filtering protocol, we collect 1.5M hours of Internet videos using physical manipulation queries of the form ``how to [task]''. To handle the uncontrolled capture, frequent shot transitions, and sparse valid interactions characteristic of in-the-wild footage, we build a coarse-to-fine three-phase automated curation pipeline, shown in Figure~\ref{fig:data_pipeline}, ultimately distilling 85K hours of pretraining data annotated with explicit 3D hand poses and event-level text descriptions; implementation details are given in Appendix~\ref{app:pipeline_data}.

\paragraph{Phase 1: Coarse-Grained Manipulation Clip Extraction.}
We first apply TransNet V2~\citep{transnetv2} (threshold $0.5$) to index shot boundaries and partition raw videos into single-shot intervals without premature file splitting. Next, a binary probe, ActionFilter, scans each single-shot interval with a non-overlapping $64$-frame sliding window---sampling $16$ frames at stride $4$ per window to align with training---and assigns a window-level score for valid hand-object interaction. Retained windows separated by less than $1\text{ s}$ are merged and cropped from source videos into candidate manipulation clips for Phase 2, retaining 38.14\% of the raw corpus duration.

\paragraph{Phase 2: Event-Level Fine Segmentation and 3D Reconstruction.}
Candidate clips from Phase 1 undergo semantic annotation and 3D reconstruction in parallel. In the \textbf{semantic branch}, a class-agnostic temporal detector, ActionLoc, first proposes candidate action start and end intervals; we then sample boundary-anchored keyframes per interval (always including start and end frames) and pass the interleaved timestamped frames in a single clip-level request to Gemini 2.5 Pro~\citep{comanici2025gemini25}, which merges over-segmented intervals of the same continuous action, rejects pseudo-actions and unsplit multi-action spans, and outputs verified single-action boundaries, normalized English descriptions, dominant operating hand, clip-level camera viewpoint, and structured \textbf{action, interacted object, and manipulation scene} tags. Concurrently, an independent viewpoint probe samples $4$ frames per candidate clip to classify first- versus third-person views and cross-checks against Gemini 2.5 Pro's clip-level viewpoint label to discard conflicting clips.

In the \textbf{3D reconstruction branch}, on the hand side, ViTPose~\citep{vitpose} localizes and crops the left and right hand regions, from which WiLoR~\citep{wilor} reconstructs 3D MANO~\citep{romero2017mano} hand poses. To address the limitations of weak-perspective projection in HaMeR-style~\citep{hamer} reconstruction methods, we further apply bundle adjustment (BA) to refine the hand reconstruction and its associated projection estimates, after which the refined hand poses are reprojected into the original image coordinate frame and temporally smoothed. In parallel, on the camera side, Depth Anything 3~\citep{da3} estimates per-frame intrinsics $\mathbf{K}_t$ and extrinsics ${}^W\mathbf{T}_{C_t}$, which are also jointly optimized via BA to ensure cross-frame geometric consistency. RGB frames, 3D hand trajectories, and camera parameters are then temporally aligned and sliced along the event-level fine boundaries into standalone manipulation episodes, retaining 33.61\% of the raw corpus duration.

\begin{figure*}[!t]
\centering
\includegraphics[width=\textwidth]{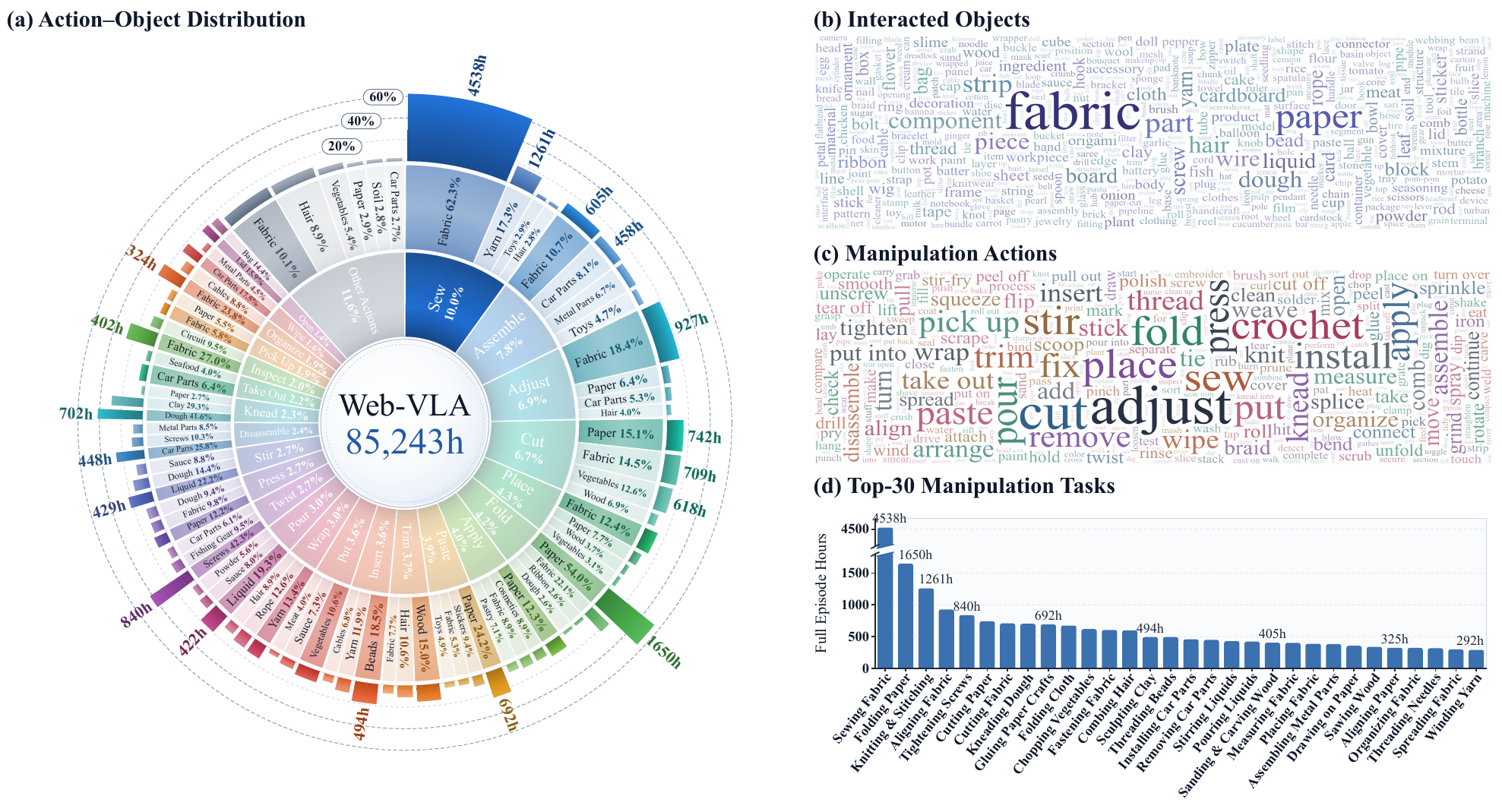}
\caption{Overview of the Stage 1 in-the-wild Internet manipulation dataset. (a) \textit{Action--Object Distribution}: over episodes with explicit action--object tags, the inner ring denotes broad action shares, the outer ring shows dominant interacted object shares within each action, and the outermost radial bars indicate within-action object proportions annotated with full-clip hours; (b) \textit{Interacted Objects}: duration-weighted word cloud of fine-grained interacted objects; (c) \textit{Manipulation Actions}: duration-weighted word cloud of fine-grained manipulation actions; (d) \textit{Top-30 Manipulation Tasks}: duration distribution of the 30 largest action--object task combinations.}
\label{fig:stage1_data}
\end{figure*}

\paragraph{Phase 3: Quality Filtering and Distribution Resampling.}
Event-level episodes undergo two-level quality filtering at both the clip and frame levels. Clip-level filtering rejects samples rendered globally unusable by severe hand trajectory jumps, residual jump cuts, multi-person interference, or unstable detection, along with clips exhibiting near-static hand motion or durations shorter than $1\text{ s}$. Recognizing that transient occlusions and frame truncations in Internet videos often corrupt local frame annotations---where discarding the entire clip would sacrifice valid manipulation supervision elsewhere in the segment---we apply a frame-level masking strategy to episodes that still retain valid interaction intervals, suppressing locally unreliable timesteps and outputting valid training frame indices to work in concert with downstream loss masking for higher data utilization. Subsequently, because common activities repeat heavily in Internet videos and easily overwhelm long-tail skills, we perform distribution \textbf{resampling} over the candidate pool at the complete-episode level. Specifically, we measure the prevalence of each episode $x$ along two dimensions: (1) a \textbf{taxonomy branch}, which aggregates fine-grained open-world actions and interacted objects into broad action and object categories via a hierarchical taxonomy and groups episodes by canonical ``action $\times$ object'' combinations; and (2) a \textbf{multimodal branch}, which extracts joint video and text embeddings via Qwen3-VL-Embedding-2B~\citep{qwen3vlembedding} and partitions episodes into $5{,}169$ semantic clusters using optimized $k$-means clustering. Within each branch, groups accumulating more total frames correspond to more common behaviors and have their sampling weights down-scaled following a power law while rare groups retain higher weights, yielding a multimodal rarity score $q_x$ and a taxonomy rarity score $t_x$ for episode $x$. Dividing $q_x$ and $t_x$ by their corpus-wide means $\bar q$ and $\bar t$ to eliminate scale discrepancies, we linearly fuse them into the final sampling weight:
\begin{equation}
\label{eq:resampling}
w_x = 0.6\,\frac{q_x}{\bar q} + 0.4\,\frac{t_x}{\bar t}.
\end{equation}
Finally, sampling without replacement according to $w_x$ selects $41{,}872{,}748$ complete episodes, totaling $85{,}242.59$ hours at 30 FPS and corresponding to a final duration retention rate of 5.68\% relative to the raw corpus.

\subsection{Pretraining and Mid-Training Data Composition}

\label{sec:data_recipe}

\paragraph{Stage 1 In-the-Wild Internet Manipulation Corpus.}
The 85K hours of in-the-wild Internet data described above constitute the sole data source for Stage 1 action pretraining, of which third-person viewpoints account for 63.5\%. As shown in Figure~\ref{fig:stage1_data}, the dataset covers 36 real-world scene categories including kitchens, repair workshops, craft studios, sewing rooms, woodworking shops, garages, and retail stores. Every episode is paired with an English action description covering 3,151 fine-grained actions and 9,617 fine-grained interacted objects; to balance open-world semantic granularity with long-tail distribution modeling, our pipeline groups them into 45 broad action categories and 166 broad object categories, forming 6,997 ``action $\times$ object'' combinations for distribution resampling. Beyond short-horizon primitives such as grasping, placing, and pressing, the corpus encompasses extensive longer-horizon, often tool-assisted dexterous operations---including sewing, assembling, cutting, folding, screwing, and stirring---spanning rigid tools, deformable fabrics and food ingredients, as well as articulated objects such as drawers and bottle caps, providing rich everyday physical interaction priors. Duration distributions, long-tail statistics, and qualitative examples appear in Appendix~\ref{app:stage1_diversity}.

\begin{figure}[!t]
\centering
\includegraphics[width=\columnwidth]{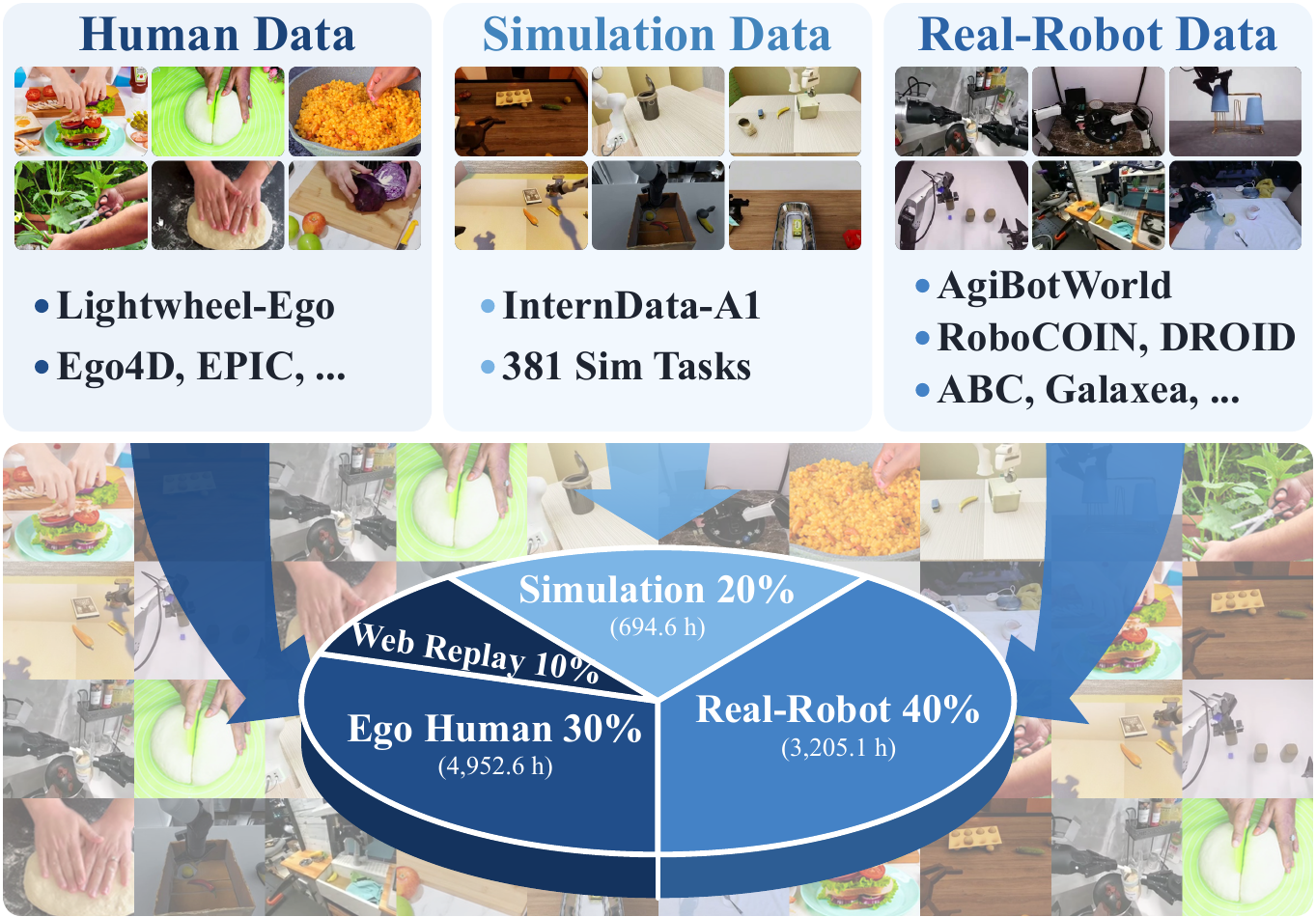}
\caption{Stage 2 mid-training data composition and sampling mixture weights, combining 8,852 hours of curated open-source data---egocentric human videos (30\%), real-robot trajectories (40\%), and simulation trajectories (20\%)---with a 10\% replay of the Stage 1 Internet corpus.}
\label{fig:stage2_data} \end{figure}

\paragraph{Stage 2 Heterogeneous Mid-Training Corpus.}
To transfer the manipulation capabilities acquired from Internet videos to physical robot control, we collect 20,061.77 hours of open-source multi-domain data and retain 8,852.26 hours for mid-training after domain-specific curation---applying 3D hand reconstruction and multimodal deduplication to unannotated human videos, alongside timestamp alignment, kinematic and static-frame filtering, and near-duplicate removal for robot and simulation trajectories (Appendix~\ref{app:stage2_details}). This corpus comprises three components: (1) 4,952.55 hours of open-source egocentric human videos---including Lightwheel-Ego~\citep{lightwheelego2026}, Ego4D~\citep{grauman2022ego4d}, EPIC-Kitchens~\citep{damen2022rescaling}, SSv2~\citep{goyal2017something}, and Ego-Exo4D~\citep{grauman2024egoexo4d}---to adapt the model to first-person observations; (2) 3,205.12 hours of single-arm and bimanual real-robot trajectories from 29 sub-datasets such as ABC~\citep{allshire2026abc}, AgiBotWorld~\citep{bu2025agibot}, MolmoAct2~\citep{fang2026molmoact2}, Galaxea~\citep{jiang2025galaxea}, RoboCOIN~\citep{wu2025robocoin}, DROID~\citep{khazatsky2024droid}, and RoboMIND~\citep{wu2024robomind} to provide physical robot action and contact supervision; and (3) 694.59 hours of InternData-A1~\citep{tian2025interndata} simulation trajectories to supplement diverse task executions. During training, these three subsets are sampled at 30\%, 40\%, and 20\%, mixed with a 10\% replay of Stage 1 Internet videos to prevent forgetting pretrained generalist capabilities (Figure~\ref{fig:stage2_data}). Sub-dataset breakdowns are in Appendix~\ref{app:stage2_details}.
\section{Unified Policy Architecture and Multi-Stage Training}
\label{sec:method}
\begin{figure*}[!t]
\centering
\includegraphics[width=\textwidth]{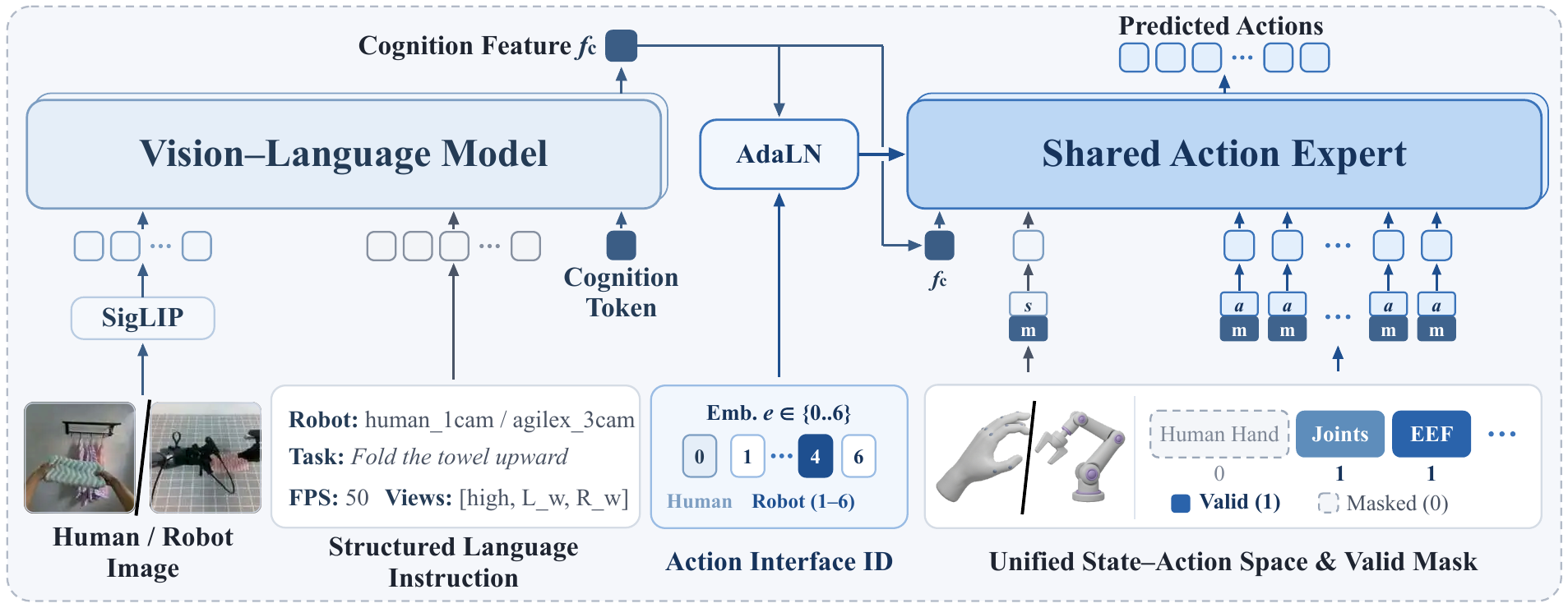}
\caption{Unified policy architecture of Web-VLA. Coupling a PaliGemma-2 3B vision-language backbone with a single shared DiT-Base diffusion action expert, Web-VLA accommodates human hands and heterogeneous robot embodiments within a unified state-action space solely via structured language instructions, discrete interface embeddings $e$, and validity masks $\mathbf{M}_t$.}
\label{fig:model_arch}
\end{figure*}

\subsection{Architecture and Unified State-Action Representation}
As illustrated in Figure~\ref{fig:model_arch}, we build our policy architecture upon VITRA~\citep{vitra}, coupling a PaliGemma-2 3B~\citep{paligemma2} vision-language model (VLM) backbone with a single shared DiT-Base~\citep{dit} diffusion action expert, and extend its unified state-action space to heterogeneous single-arm, bimanual, and multi-fingered dexterous robot embodiments. At control step $t$, the VLM takes single- or multi-view visual observations $\mathbf{o}_t$ together with a structured language instruction $\ell$ encoding the embodiment identifier, task description, native frame rate, and camera view list. Concurrently, the shared DiT receives a unified proprioceptive state $\mathbf{s}_t \in \mathbb{R}^{212}$---populated with current camera-frame absolute wrist poses and MANO joint angles for human hands, or corresponding joint, end-effector, and gripper states for robots---whose missing entries are zero-filled, concatenated with a binary validity mask, and projected via an MLP to predict a future continuous action chunk of horizon $H$, $\mathbf{A}_t = [\mathbf{a}_{t+1}, \dots, \mathbf{a}_{t+H}] \in \mathbb{R}^{H \times 192}$.

\paragraph{Unified Cross-Embodiment State-Action Space.}
Unlike approaches relying on explicit human-to-robot kinematic retargeting~\citep{wang2026egoinfinity}, decoupled human-intention experts~\citep{xie2026mothra}, or forced cross-embodiment slot merging, we extend the unified human-robot state-action formulation of VITRA~\citep{vitra} into a broader multi-embodiment layout with mutually disjoint physical slots for human hands, robot arm joints, end-effectors (EEFs), parallel grippers, and multi-fingered dexterous hands, with full slot definitions and normalization detailed in Appendix~\ref{app:training_details} and Table~\ref{tab:action_space}. Following VITRA~\citep{vitra}, all embodiments share a single set of PaliGemma-2 and DiT-Base parameters and append a learnable \textit{Cognition Token} to the VLM input sequence to extract its final-layer hidden state $\mathbf{f}_c$; to route heterogeneous robot control interfaces within this expanded space, we pair $\mathbf{f}_c$ with $7$ discrete action-interface embeddings $e \in \{0,\dots,6\}$ corresponding to human bimanual hands, single-arm joint-plus-EEF, single-arm joint-only, single-arm EEF-only, and their three bimanual counterparts. After linear projection, $\mathbf{f}_c$ serves both as a causal prefix token prepended before the proprioceptive state and noisy action chunk in DiT self-attention, and as a global conditioning vector summed with the diffusion timestep embedding and discrete interface embedding $e$ to modulate each DiT block via AdaLN without cross-attention layers. Because $e$ encodes only macroscopic arm topology and control mode, adapting to high-DoF multi-fingered dexterous hands directly reuses the corresponding arm-type interface embedding while structured instructions and the validity mask $\mathbf{M}_t$ deactivate parallel-gripper slots $[128, 130)$ and activate dexterous-hand joint slots $[130, 174)$, requiring neither new interface categories nor architectural modifications. Denoting the conditioning context as $\mathbf{c}_t = (\mathbf{o}_t, \ell, \mathbf{s}_t, e)$, we follow VITRA~\citep{vitra} in applying an element-wise validity mask $\mathbf{M}_t \in \{0, 1\}^{H \times 192}$ to mask out inactive embodiment slots and invalid timesteps, minimizing the diffusion denoising loss solely over active dimensions:
\begin{equation}
\label{eq:diffusion_loss}
\mathcal{L}_{\text{diff}} = \mathbb{E}_{\boldsymbol{\epsilon},\, k} \!\left[ \frac{\left\| \mathbf{M}_t \odot \left(\hat{\boldsymbol{\epsilon}}_\theta(\mathbf{A}_t^{(k)}, k, \mathbf{c}_t) - \boldsymbol{\epsilon}\right) \right\|_2^2}{\|\mathbf{M}_t\|_1} \right],
\end{equation}
where $\boldsymbol{\epsilon} \sim \mathcal{N}(\mathbf{0}, \mathbf{I})$ and $\mathbf{A}_t^{(k)}$ denotes the noisy action chunk at diffusion step $k$. At inference time, action chunks are generated via iterative DDIM~\citep{song2021ddim} denoising, with diffusion schedules detailed in Appendices~\ref{app:training_details}--\ref{app:rsi_details}. This unified design enables the shared backbone and diffusion expert to absorb generalist hand-object interaction priors in pretraining and autonomously adapt internal representations across viewpoints and embodiments in later stages without manual retargeting or hard slot alignment.

\subsection{Three-Stage Progressive Training and Adaptation}
\subsubsection{Stage 1: In-the-Wild Internet Action Pretraining}
Stage 1 conducts action pretraining exclusively on the 85K-hour in-the-wild Internet manipulation corpus curated in Section~\ref{sec:data_recipe}. Following the camera-centric human action formulation in VITRA~\citep{vitra}, when sampling an observation timestep $t$ online to construct an action chunk of horizon $H$, we use the per-frame camera extrinsics ${}^W\mathbf{T}_{C_t}$ and ${}^W\mathbf{T}_{C_{t+i}}$ estimated by the 3D reconstruction branch (Section~\ref{sec:preprocess}) to transform future hand poses ${}^{C_{t+i}}\mathbf{T}_{h, t+i}$ at frame $t+i$ into the current observation camera coordinate frame $C_t$, eliminating coordinate drift caused by camera motion:
\begin{equation}
\label{eq:cam_transform}
{}^{C_t}\mathbf{T}_{h, t+i} = \left({}^{W}\mathbf{T}_{C_t}\right)^{-1} {}^{W}\mathbf{T}_{C_{t+i}}\, {}^{C_{t+i}}\mathbf{T}_{h, t+i},
\end{equation}
for $i = 1, \dots, H$. Step-wise 3D wrist translation and 3D Euler-angle deltas between ${}^{C_t}\mathbf{T}_{h, t+i-1}$ and ${}^{C_t}\mathbf{T}_{h, t+i}$ are then extracted, concatenated with 15 local MANO joint Euler angles per hand, and populated into the 102-D human-hand action subspace (Appendix Table~\ref{tab:action_space}), with $\mathbf{M}_t$ masking out unimanual inactive hands, transient occlusions, and out-of-bound boundary steps.

To improve robustness against diverse viewpoints and framing variations in wild videos, we follow VITRA~\citep{vitra} in applying trajectory-aware geometric and photometric augmentations---including viewport-constrained perspective warping with synchronized 3D hand rotation, prompt-consistent horizontal flipping, conditional color jittering, and random state dropout (detailed in Appendix~\ref{app:training_details}).
Optimization uses AdamW~\citep{loshchilov2019adamw} with the SigLIP~\citep{zhai2023siglip} visual encoder frozen throughout: we first freeze the language backbone to train the DiT alone before unfreezing the language backbone for joint fine-tuning with differential learning rates, and draw multiple diffusion noise samples per VLM forward pass to maximize compute efficiency. Full hyperparameters and training budgets for Stages 1 and 2 are provided in Appendix~\ref{app:training_details}.

\subsubsection{Stage 2: Heterogeneous Cross-Embodiment Mid-Training}
Initialized from Stage 1 weights, Stage 2 jointly trains on the 8,852.26 hours of open-source multi-domain data described in Section~\ref{sec:data_recipe} mixed with a 10\% replay of Stage 1 Internet videos. Each training batch blends all four data sources according to the ratios in Figure~\ref{fig:stage2_data}: open-source egocentric human videos are transformed into the current camera frame via Eq.~\eqref{eq:cam_transform} and mapped into the same 102-D human-hand subspace, while all samples route AdaLN conditioning in the shared DiT through their action-interface embedding $e$ and optimize Eq.~\eqref{eq:diffusion_loss} solely over active embodiment slot masks. Optimization follows Stage 1's frozen visual encoder and progressive differential fine-tuning schedule---initially freezing the language backbone to adapt newly activated robot slots and interface embeddings without disrupting pretrained vision-language priors---allowing the policy to bridge third-person human manipulation knowledge into first-person and heterogeneous robot control spaces while retaining open-world Internet priors.

\subsubsection{Stage 3: Astra-Guided Multi-Source Post-Training}
\label{sec:sft}
For downstream adaptation, starting from Stage 2 weights, we unfreeze the entire model, including the SigLIP visual encoder, and co-train on target demonstrations together with a compact set of task-relevant auxiliary trajectories retrieved from the combined Stage 1/2 pool via Qwen3-VL-Embedding-2B~\citep{qwen3vlembedding} cosine similarity and organized into a three-level candidate tree spanning ``Human/Robot $\rightarrow$ Viewpoint and Domain $\rightarrow$ Downstream Task''. To eliminate manual ratio tuning, the agent Astra conducts automated hierarchical recursive self-improvement (RSI) search to optimize sub-domain mixture weights top-down from validation feedback within fixed data and iteration budgets. On RoboTwin 2.0, strictly adhering to the C2R supervision rule, we first pre-specialize the policy on the Astra-selected multi-source mixture for 100k steps on 16 GPUs and subsequently perform final fine-tuning exclusively on target Clean demonstrations for 100k steps on 8 GPUs. Formalizations of prototype retrieval and batch-parallel RSI updates, training hyperparameters, and compute configurations are detailed in Appendix~\ref{app:rsi_details}.
\section{Experiments}

\subsection{Simulation Benchmark Evaluation}
\label{sec:sim_eval}

\paragraph{Evaluation Protocol.}
We evaluate generalization on the RoboTwin 2.0~\citep{robotwin2} benchmark built upon the simulated Aloha-AgileX bimanual platform under the C2R protocol. The benchmark encompasses 50 standardized manipulation tasks: strictly following the official protocol, downstream training uses only 50 Clean demonstration trajectories per task, totaling 2,500 trajectories, without exposing the model to any Random-domain demonstrations throughout pre-specialization or fine-tuning. After completing the multi-stage training described in Section~\ref{sec:method} and multi-task fine-tuning on Clean demonstrations, we conduct 100 independent evaluation rollouts per task under both in-domain Clean and OOD Random environments---featuring randomized backgrounds, lighting, tabletop textures, distractor clutter, and initial object poses---reporting 50-task mean success rates for Clean, Random, and their overall average.

\begin{figure}[!t]
\centering
\includegraphics[width=\columnwidth]{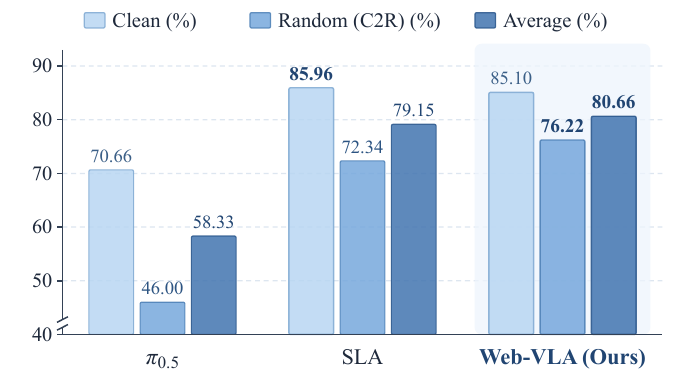}
\caption{Comparison of 50-task mean success rates (\%) on the RoboTwin 2.0 benchmark across Clean (in-domain), Random (C2R), and overall Average settings. Baseline scores are sourced from the official leaderboard.}
\label{fig:robotwin_c2r}
\end{figure}

\begin{figure*}[!t]
\centering
{\setlength{\unitlength}{1bp}\begin{picture}(486,237.005)\put(0,0){\includegraphics[width=486bp]{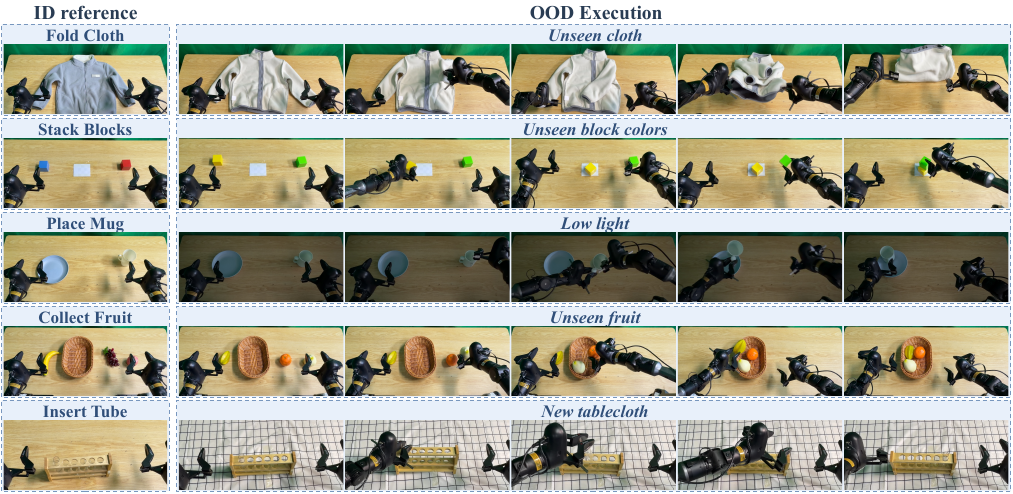}}\put(12,226.2){\textcolor{white}{\rule{62bp}{10.5bp}}}\put(15.6,227.79){\fontsize{9.41}{11}\selectfont\textbf{\textcolor[rgb]{0.1608,0.2353,0.3255}{ID Reference}}}\end{picture}}
\caption{Real-world execution rollouts on the PiPER bimanual platform across five manipulation tasks, pairing an ID reference frame (left) with representative OOD rollouts (right).}
\label{fig:real_arm}
\end{figure*}

\begin{table*}[!t]
\centering
\small
\caption{Real-world OOD task success rates (\%) on the dual-arm parallel-gripper platform (PiPER) and bimanual dexterous-hand platform (Sharpa) across three perturbation axes, with all policies trained exclusively on ID demonstrations.}
\label{tab:real_arm}
\begingroup
\setlength{\tabcolsep}{2pt}
\renewcommand{\arraystretch}{1.21}
\newcommand{\realModelPair}{$\pi_{0.5}$ & Web-VLA}
\makeatletter
\newcommand{\realMeanBand}{%
\noalign{\vbox to 0pt{%
\color[gray]{0.94}%
\hrule width\linewidth height\dimexpr\ht\@arstrutbox+\dp\@arstrutbox\relax
\vss}}}
\makeatother
\begin{tabular*}{\textwidth}{@{\extracolsep{\fill}}lccccccccc@{}}
\toprule
& & \multicolumn{2}{c}{\textbf{Unseen Objects}}
& \multicolumn{2}{c}{\textbf{Table Texture}}
& \multicolumn{2}{c}{\textbf{Lighting Shift}}
& \multicolumn{2}{c}{\textbf{OOD Avg.}} \\
\cmidrule(lr){3-4}\cmidrule(lr){5-6}\cmidrule(lr){7-8}\cmidrule(l){9-10}
\raisebox{1.45ex}[0pt][0pt]{\textbf{Platform}} & \raisebox{1.45ex}[0pt][0pt]{\textbf{Task}} & \realModelPair & \realModelPair & \realModelPair & \realModelPair \\
\midrule
& Fold Cloth & 55.0 & \textbf{75.0} & 55.0 & \textbf{70.0} & 65.0 & \textbf{85.0} & 58.3 & \textbf{76.7} \\
& Stack Blocks  & 40.0 & \textbf{65.0} & 45.0 & \textbf{65.0} & \textbf{50.0} & 45.0 & 45.0 & \textbf{58.3} \\
\raisebox{-0.60\normalbaselineskip}[0pt][0pt]{\begin{tabular}[c]{@{}l@{}}\textbf{Dual-Arm}\\[-1.5pt]\textbf{(PiPER)}\end{tabular}} & Place Mug     & 65.0 & \textbf{80.0} & 60.0 & \textbf{70.0} & 65.0 & \textbf{80.0} & 63.3 & \textbf{76.7} \\
& Collect Fruit & 60.0 & \textbf{80.0} & 70.0 & \textbf{85.0} & 70.0 & \textbf{80.0} & 66.7 & \textbf{81.7} \\
& Insert Tube   & 35.0 & \textbf{50.0} & \textbf{40.0} & 35.0 & 25.0 & \textbf{40.0} & 33.3 & \textbf{41.7} \\
\realMeanBand
& \textbf{Average} & 51.0 & \textbf{70.0} & 54.0 & \textbf{65.0} & 55.0 & \textbf{66.0} & 53.3 & \textbf{67.0} \\
\midrule
& Spray Water & 30.0 & \textbf{55.0} & 40.0 & \textbf{60.0} & 35.0 & \textbf{50.0} & 35.0 & \textbf{55.0} \\
\raisebox{-0.60\normalbaselineskip}[0pt][0pt]{\begin{tabular}[c]{@{}l@{}}\textbf{DexHand}\\[-1.5pt]\textbf{(Sharpa)}\end{tabular}} & Fold Cloth & 40.0 & \textbf{70.0} & 50.0 & \textbf{70.0} & 55.0 & \textbf{75.0} & 48.3 & \textbf{71.7} \\
& Unscrew a Cap  & 25.0 & \textbf{45.0} & 35.0 & \textbf{50.0} & \textbf{40.0} & 35.0 & 33.3 & \textbf{43.3} \\
\realMeanBand
& \textbf{Average} & 31.7 & \textbf{56.7} & 41.7 & \textbf{60.0} & 43.3 & \textbf{53.3} & 38.9 & \textbf{56.7} \\
\bottomrule
\end{tabular*}
\endgroup
\end{table*}

\paragraph{Main Results.}
Figure~\ref{fig:robotwin_c2r} summarizes the 50-task average success rates across both evaluation splits, with full per-task Clean and Random comparisons presented in Appendix~\ref{app:robotwin_results}. Web-VLA attains \textbf{85.10\%} under Clean, \textbf{76.22\%} under Random (C2R), and \textbf{80.66\%} in overall Average---substantially outperforming the training-from-scratch baseline (38.80\% on Random) and surpassing strong pure VLA baselines $\pi_{0.5}$~\citep{pi05} and SLA~\citep{sla} to rank first in both Random generalization and overall Average, while exhibiting the smallest Clean-to-Random degradation ($-8.88$ percentage points vs.\ $-13.62$ for SLA and $-24.66$ for $\pi_{0.5}$). These results show that explicit action pretraining on in-the-wild Internet manipulation videos rich in third-person viewpoints equips VLA policies with markedly stronger generalization under severe visual and environmental distribution shifts than standard robot-only or egocentric-only baselines.

\subsection{Real-World Out-of-Distribution Evaluation}
\label{sec:real_eval}

\begin{figure}[!tb]
\centering
\includegraphics[width=\linewidth]{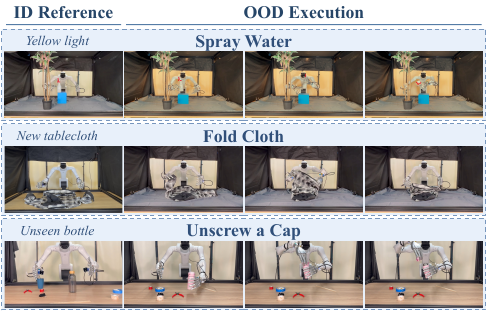}
\caption{Real-world execution rollouts on the Sharpa bimanual dexterous-hand platform across three tasks, pairing an ID reference frame (left) with representative OOD rollouts (right).}
\label{fig:real_dex}
\end{figure}

\paragraph{Real-World Setting.}
We evaluate Web-VLA on two distinct bimanual hardware platforms across eight tasks, where all policies are trained on in-domain (ID) demonstrations and uniformly tested under three OOD perturbations: unseen object instances of the same category, tabletop texture shifts, and lighting variations. PiPER uses dual parallel-jaw grippers across five tasks covering deformable manipulation, handover, sorting, and precision assembly: \emph{Fold Cloth}, \emph{Stack Blocks}, \emph{Place Mug}, \emph{Collect Fruit}, and \emph{Insert Tube} (Figure~\ref{fig:real_arm}). Sharpa uses 22-DoF Sharpa Wave dexterous hands on three tasks: \emph{Spray Water}, \emph{Fold Cloth}, and \emph{Unscrew a Cap} (Figure~\ref{fig:real_dex}).

\paragraph{Evaluation Protocol.}
On each platform, Web-VLA and $\pi_{0.5}$ are each fine-tuned into a single multi-task policy under identical budgets using 50 teleoperated ID demonstrations per task on PiPER and 100 per task on Sharpa. During evaluation, each perturbation is applied one factor at a time across 20 independent trials per method. We compute each task's mean success rate across the three OOD conditions and average across tasks for the platform-level score. Additional setup details appear in Appendix~\ref{app:real_setup}.

\paragraph{Overall Multi-Task Performance.}
As shown in Table~\ref{tab:real_arm}, Web-VLA outperforms $\pi_{0.5}$ on all eight tasks, averaging 67.0\% on PiPER and 56.7\% on Sharpa (+13.7 and +17.8 percentage points). On PiPER, it improves every task by 8.4 to 18.4 points, showing consistent gains across diverse bimanual skills. The larger gain on Sharpa indicates that human-hand action pretraining transfers well to multi-fingered control for fine-grained dexterous tasks.

\paragraph{Robustness Across OOD Axes.}
Web-VLA achieves its largest gains on unseen objects, outperforming $\pi_{0.5}$ on all tasks by an average of 19.0 points on PiPER and 25.0 on Sharpa. It also yields consistent gains across most tasks under table texture (+11.0 and +18.3) and lighting shifts (+11.0 and +10.0). Overall, pretraining on diverse Internet videos builds object-level manipulation priors and visual invariance to scene and lighting shifts in real-world settings.

\subsection{Ablation Studies}
To systematically isolate the contribution of our core design choices under controlled conditions, we conduct ablation experiments on the RoboTwin 2.0 C2R benchmark examining the multi-stage training paradigm, the role of third-person Internet videos, and mid-training data replay, with quantitative results summarized in Table~\ref{tab:ablation}.

\begin{table}[t]
\centering
\caption{Core ablation results on the RoboTwin 2.0 C2R benchmark (50-task average success rate, \%). Under \textbf{Stage 1}, ``Ego+Exo'' uses the full in-the-wild Internet corpus, whereas ``Ego Only'' uses only its first-person subset; \textbf{Stage 2} indicates whether mid-training and 10\% replay from the corresponding Stage 1 corpus (Ego-only replay for ``Ego Only'') are enabled; and variants without \textbf{RSI} perform standard supervised fine-tuning on target data under an equivalent compute budget.}
\label{tab:ablation}
\vspace{3pt}
{\footnotesize
\setlength{\tabcolsep}{3pt}
\renewcommand{\arraystretch}{1.20}
\begin{tabular*}{\columnwidth}{@{\extracolsep{\fill}} l ccc r @{}}
\toprule
& \multicolumn{3}{c}{\textbf{Training Stages \& Mixture}} & \\
\cmidrule(lr){2-4}
\textbf{Variant} & \textbf{Stage 1} & \textbf{Stage 2} & \textbf{RSI} & \textbf{C2R (\%)} $\uparrow$ \\
\midrule
From Scratch & \textcolor{black!35}{--} & \textcolor{black!35}{--} & \textcolor{black!35}{--} & 38.80 \\
Stage 2 Only & \textcolor{black!35}{--} & w/o Replay & \textcolor{black!35}{--} & 53.76 \\
Stage 1 Only & Ego+Exo & \textcolor{black!35}{--} & \textcolor{black!35}{--} & 54.24 \\
Stage 1 + Stage 2 & Ego+Exo & 10\% Replay & \textcolor{black!35}{--} & 65.02 \\
\midrule
\begin{tabular}[t]{@{}l@{}}w/o Third-Person\\[-1.5pt]Videos\end{tabular} & Ego Only & 10\% Replay & \textcolor{black!35}{--} & 57.06 \\
w/o Stage 2 Replay & Ego+Exo & w/o Replay & \checkmark & 68.44 \\
\midrule
\textbf{Web-VLA (Full)} & \textbf{Ego+Exo} & \textbf{10\% Replay} & \checkmark & \textbf{76.22} \\
\bottomrule
\end{tabular*}}
\end{table}

\paragraph{Contribution of Progressive Multi-Stage Training.}
As shown in Table~\ref{tab:ablation}, fine-tuning \textit{From Scratch} yields a 38.80\% C2R success rate and \textit{Stage 2 Only} reaches 53.76\%, whereas skipping Stage 2 to directly fine-tune after Stage 1 Internet pretraining already achieves 54.24\%---slightly exceeding \textit{Stage 2 Only} and showing that 3D hand action pretraining on wild videos independently imparts effective manipulation priors despite third-person viewpoint and human-hand embodiment gaps. Cascading Stage 1 and Stage 2 substantially lifts the success rate to 65.02\% ($+10.78$ and $+11.26$ percentage points over each single stage), confirming both mid-training's bridging role in cross-viewpoint and cross-embodiment alignment and the strong complementary gain of wild Internet data atop nearly 8.9K hours of open-source egocentric and robot data. Finally, adding Astra-guided RSI mixture optimization brings the full model to \textbf{76.22\%} ($+11.20$ percentage points), validating task-relevant multi-source retrieval and automated ratio search.

\paragraph{Impact of Third-Person Internet Videos.}
Without RSI and under identical training token budgets, we remove the 63.5\% third-person videos from the 85K-hour corpus and use only the remaining 31K-hour first-person subset for Stage 1 pretraining and Stage 2's 10\% replay (\textit{w/o Third-Person Videos}). Despite closer alignment with robot viewpoints, this variant attains only 57.06\%---a modest $+3.30$ percentage-point gain over \textit{Stage 2 Only} (53.76\%)---whereas retaining third-person videos adds a further 7.96 percentage points to reach 65.02\% (over 70\% of Internet pretraining's total gain), confirming that open-world object, scene, and interaction diversity outweighs near-viewpoint alignment.

\paragraph{Effect of Internet Data Replay in Mid-Training.}
Holding full Stage 1 pretraining and Stage 3 post-training fixed, removing the 10\% Stage 1 Internet video replay from Stage 2 mid-training (\textit{w/o Stage 2 Replay}) reduces the average C2R success rate from 76.22\% to 68.44\% ($-7.78$ percentage points). This confirms that maintaining modest Internet video replay during heterogeneous mid-training effectively mitigates catastrophic forgetting across cross-embodiment adaptation, preserving the generalist open-world hand-object interaction priors acquired in Stage 1.
\FloatBarrier
\section{Conclusion}
We presented Web-VLA, validating in-the-wild Internet manipulation videos rich in third-person viewpoints as an effective primary data source for generalist VLA action pretraining. Through a coarse-to-fine automated curation pipeline, we distill 85K hours of manipulation data annotated with event-level descriptions and 3D hand actions from 1.5M hours of raw Internet videos; operating within a unified state-action space free of hard kinematic retargeting, Web-VLA sequentially undergoes Internet action pretraining, heterogeneous mid-training, and Astra-guided multi-source downstream fine-tuning to transfer open-world hand-object interaction priors to cross-viewpoint and multi-embodiment robot control. Across the RoboTwin 2.0 C2R simulation benchmark and real-world out-of-distribution evaluations on both tabletop robotic arms and multi-fingered dexterous hands, Web-VLA consistently outperforms compared baselines. Ablation studies further demonstrate that even on top of nearly 8,900 hours of open-source egocentric human and multi-domain robot data, incorporating predominantly third-person in-the-wild Internet action pretraining delivers substantial complementary generalization gains, highlighting the central value of Internet videos in scaling embodied manipulation learning.

\bibliographystyle{icml2027}

\begingroup \setlength{\bibsep}{0pt} \providecommand{\bibfont}{} \renewcommand{\bibfont}{\small\linespread{0.89}\selectfont} \bibliography{references} \endgroup

\clearpage
\appendix
\onecolumn
\section{Supplementary Details and Extended Evaluations}
\raggedbottom \setlength{\intextsep}{7pt plus 2pt minus 2pt} \setlength{\textfloatsep}{8pt plus 2pt minus 2pt} \setlength{\floatsep}{7pt plus 2pt minus 2pt} \setlength{\abovedisplayskip}{5pt plus 2pt minus 2pt} \setlength{\belowdisplayskip}{5pt plus 2pt minus 2pt} \setlength{\parskip}{3.5pt plus 1pt minus 1pt}
\providecommand{\pbox}[2]{\parbox[t]{#1}{\raggedright #2\strut}}
\providecommand{\cbox}[1]{\begin{tabular}[t]{@{}c@{}}#1\end{tabular}}

\subsection{Implementation Details of the Data Curation Pipeline}
\label{app:pipeline_data}

This subsection details the training and inference configurations of the three lightweight models in our data curation pipeline (Section~\ref{sec:preprocess}), the event-level Gemini 2.5 Pro annotation protocol, the two-level quality filtering thresholds and distribution resampling formulations, as well as quantitative 3D hand pose reconstruction evaluations.

\paragraph{Lightweight Screening and Localization Models.}
ActionFilter, ActionLoc, and the independent viewpoint classifier are trained as lightweight task-specific probe heads atop a shared, frozen V-JEPA 2 ViT-L~\citep{vjepa} video encoder with spatial patch size $16$, temporal tubelet size $2$, and 3D Rotary Position Embeddings. Training datasets for all three probes are sampled from open Internet videos with supervision generated by Gemini 2.5 Pro~\citep{comanici2025gemini25}, and only the probe heads are optimized at $256 \times 256$ resolution in \texttt{bfloat16} mixed precision, as summarized in Table~\ref{tab:pipeline_modules}:
\begin{itemize}
\setlength{\itemsep}{2pt}\setlength{\parskip}{0pt}\setlength{\topsep}{3pt}
\item \textbf{ActionFilter}: Attaches a 4-layer, 16-head Attentive Pooler binary classification probe atop frozen backbone tokens, trained with binary cross-entropy loss for $1$ epoch on $2.31\text{M}$ Internet video clips ($2 \times 3$ spatiotemporal views, where each clip spans $64$ raw frames sampled at stride $4$ into $16$ frames). To align training and inference temporal scales, online inference scans each TransNet V2~\citep{transnetv2} (threshold $0.5$) single-shot interval with a non-overlapping $64$-frame sliding window ($16$ frames at stride $4$) to produce a single window-level score, retaining windows with score $\ge 0.45$ and merging adjacent retained spans separated by less than $1\text{ s}$ before cropping candidate manipulation clips.
\item \textbf{ActionLoc}: Attaches a class-agnostic single-class ActionFormer~\citep{zhang2022actionformer} temporal detection probe atop spatially pooled backbone tokens, trained for $2$ epochs on $1.21\text{M}$ Internet manipulation clips using Focal Loss for foreground action classification and 1D DIoU Loss for left/right boundary offset regression (AdamW, weight decay $0.05$, cosine learning-rate decay to $0$). Both training and single-window inference draw three consecutive $64$-frame clips at stride $4$ ($192$ sampled frames spanning $768$ raw frames, or $25.6\text{ s}$ at $30\text{ FPS}$), which V-JEPA 2 encodes via size-$2$ temporal tubelets into $96$ temporal grid tokens ($\approx 0.27\text{ s}$ resolution); clips longer than $25.6\text{ s}$ at inference are evaluated via overlapping $768$-frame sliding windows and post-processed with 1D NMS and short-gap snapping (capped at $200$ proposals) into candidate action intervals.
\item \textbf{Independent Viewpoint Classifier}: Employs a 4-layer, 16-head Attentive Pooler binary probe isomorphic to ActionFilter atop the frozen backbone, trained with cross-entropy loss for $5$ epochs on spot-checked first- and third-person Internet clips ($16$ frames at stride $4$ per $64$-frame window, $4 \times 2$ spatiotemporal views). Leveraging V-JEPA 2's variable-length RoPE and cross-attention pooling, online inference uniformly samples $4$ frames across each merged candidate clip to predict a clip-level egocentric probability (threshold $0.30$), cross-verifying against Gemini 2.5 Pro's clip-level viewpoint label in Phase 2 to discard clips with conflicting predictions.
\end{itemize}

\begin{table}[!htbp]
\centering
\caption{Training and inference configurations of the three lightweight probe modules in the data curation pipeline. All modules share a frozen V-JEPA 2 ViT-L visual backbone and train only task-specific probe heads on Gemini 2.5 Pro-annotated Internet video clips at $256\times 256$ resolution in \texttt{bfloat16} precision; $4\text{L}, 16\text{H}$ denotes 4 probe layers with 16 attention heads.}
\label{tab:pipeline_modules}

{\footnotesize
\setlength{\tabcolsep}{3.0pt}

\renewcommand{\arraystretch}{1.14}
\begin{tabular*}{\textwidth}{@{\extracolsep{\fill}} l l l c l l @{}}
\toprule
& & \multicolumn{3}{c}{\textbf{Training Configuration}} & \\
\cmidrule(lr){3-5}
\textbf{Module} & \textbf{Task Head} & \textbf{Training Data} & \textbf{BS / Ep.} & \textbf{Spatiotemporal Input} & \textbf{Inference \& Decision} \\
\midrule
ActionFilter & Attentive Pooler ($4\text{L}, 16\text{H}$) & 2.31M Internet clips & 32 / 1 & \pbox{2.85cm}{16 frames (stride 4),\\$2{\times}3$ views} & \pbox{3.45cm}{64-frame window (16f, stride 4),\\thr.\ 0.45, merge gap $<1\text{ s}$} \\
ActionLoc & 1-Class ActionFormer & 1.21M Internet clips & 64 / 2 & \pbox{2.85cm}{64 frames (stride 4)\\${\times}3$ segs ($96$ tokens)} & \pbox{3.45cm}{768-frame window + 1D NMS,\\capped at 200 proposals} \\
View Classifier & Attentive Pooler ($4\text{L}, 16\text{H}$) & Spot-checked view clips & 32 / 5 & \pbox{2.85cm}{16 frames (stride 4),\\$4{\times}2$ views} & \pbox{3.45cm}{4 uniform frames (thr.\ 0.30),\\cross-check with Gemini 2.5 Pro} \\
\bottomrule
\end{tabular*}}
\end{table}

\paragraph{Event-Level Gemini 2.5 Pro Annotation Protocol.}
In Phase 2, for each candidate clip, we extract boundary-anchored keyframes within every ActionLoc candidate interval---sampling at least $3$ frames (onset, midpoint, and offset) for short intervals so adjacent proposals share boundary frames, and denser uniform keyframes (e.g., $7$ frames) for multi-second intervals---and pass the timestamp-interleaved keyframes in a single clip-level request to Gemini 2.5 Pro. The model first predicts clip-level metadata---camera viewpoint (egocentric or left-side, right-side, and front-facing third-person views), multi-person presence, and scene category---and then verifies each candidate interval: merging over-segmented adjacent intervals that depict the same continuous action, while discarding non-physical pseudo-actions (static camera jitter, communicative gestures, passive object displays, screen UI interactions, and gaming footage) as well as compound intervals containing multiple unsplit actions. Retained single-action manipulation episodes must simultaneously satisfy seven criteria: an identifiable human actor, visible hand motion, an observable physical state change induced on a target object, complete action onset and offset, a well-defined target object, an unambiguous manipulation manner, and clearly visible hands. English action descriptions are standardized into three canonical syntactic templates---basic verb-object (\texttt{[verb] [object]}), tool-mediated interaction (\texttt{use [tool] to [verb] [object]}), and spatial placement (\texttt{put [object] [prep.] [destination]})---omitting personal names and handedness words while recording left, right, or bimanual hand dominance in a dedicated field alongside structured multi-level tags for action, interacted object, and manipulation scene.

\paragraph{Two-Level Quality Filtering and Distribution Resampling Details.}
Phase 3 clip-level filtering discards anomalous trajectories exhibiting missing poses, residual jump cuts, multi-person interference, valid duration under $1\text{ s}$ or $15$ frames at $15\text{ Hz}$, more than $3$ missing hand-pose frames within any contiguous $25$-frame window, or peak wrist velocity exceeding $3.0\text{ m/s}$; for retained clips, frame-level masking suppresses static or locally corrupted timesteps and exports valid training frame masks for pretraining loss computation. In the multimodal branch of distribution resampling, spherical $k$-means partitions $L_2$-normalized $2{,}048$-D Qwen3-VL-Embedding-2B features into $15{,}000$ initial clusters and greedily merges mutual top-$50$ nearest-neighbor clusters in descending order of centroid cosine similarity $\ge 0.90$, subject to a minimum pairwise intra-group centroid similarity of $0.65$ and a 10th-percentile similarity of $0.80$, yielding $5{,}169$ merged semantic clusters. In the taxonomy branch, broad ``action $\times$ object'' pairs containing at least $50$ episodes and $50{,}000$ cumulative valid frames form $3{,}342$ standalone groups, whereas sparser combinations fall back to grouping by broad action category. Letting $n_x$ denote the valid training frame count of episode $x$ and $N_d(g)$ denote the cumulative valid frames of group $g$ in branch $d$, we sort groups within each branch in ascending order of frame count, set the high-frequency threshold $T_d$ to the group size at the 10\% cumulative frame quantile, and apply power-law down-weighting with exponent $0.6$ to head groups:
\[
r_d(g)=\min\!\left\{1,\left(\frac{T_d}{N_d(g)}\right)^{0.6}\right\},
\qquad q_x=\sqrt{n_x}\,r_c(c_x),
\qquad t_x=\sqrt{n_x}\,r_{d_x}(g_x)\,h_x ,
\]
where $r_c(c_x)$ and $r_{d_x}(g_x)$ denote the multimodal cluster and taxonomy group rarity factors, respectively, and $h_x \in [0.5, 1.5]$ is a frame-quality factor linearly mapped from the within-source quantile of valid-frame ratio. After obtaining the normalized fused weight $w_x$ via Eq.~\eqref{eq:resampling}, we independently draw $u_x \sim \mathrm{Uniform}(0,1)$ and sample complete episodes without replacement in descending order of $\log(u_x)/w_x$ until reaching the target frame budget.

\paragraph{3D Hand Pose Reconstruction Evaluation.}
We evaluate the 3D hand pose accuracy of our 3D reconstruction branch on a held-out split of OakInk~\citep{oakink} equipped with ground-truth 3D hand annotations and calibrated camera parameters across both egocentric (Ego) and third-person (Exo) views. Reporting global Mean Per-Joint Position Error (MPJPE), root-relative wrist-aligned error (RR-MPJPE), and Procrustes-aligned error (PA-MPJPE), we conduct a fair comparison on identical evaluation data and protocols against standalone per-frame HaMeR~\citep{hamer} and WiLoR~\citep{wilor} baselines without BA projection refinement or temporal smoothing. As shown in Table~\ref{tab:oakink_hand_pose}, while maintaining comparable local articulation accuracy (PA-MPJPE), our pipeline substantially reduces global localization and wrist-aligned errors across both viewpoints, lowering third-person MPJPE to $109.82\text{ mm}$ and RR-MPJPE to $52.31\text{ mm}$ and providing reliable 3D hand motion supervision for cross-viewpoint action pretraining.

\begin{table}[!htbp]
\centering
\caption{Comparison of 3D hand pose reconstruction errors on the held-out OakInk split (in mm; $\downarrow$ lower is better).}
\label{tab:oakink_hand_pose}

{\footnotesize
\setlength{\tabcolsep}{5pt}

\renewcommand{\arraystretch}{1.12}
\begin{tabular*}{\textwidth}{@{\extracolsep{\fill}} l ccc ccc @{}}
\toprule
& \multicolumn{3}{c}{\textbf{Egocentric (Ego)}} & \multicolumn{3}{c}{\textbf{Third-Person (Exo)}} \\
\cmidrule(lr){2-4} \cmidrule(lr){5-7}
\textbf{Method} & \textbf{MPJPE} $\downarrow$ & \textbf{RR-MPJPE} $\downarrow$ & \textbf{PA-MPJPE} $\downarrow$ & \textbf{MPJPE} $\downarrow$ & \textbf{RR-MPJPE} $\downarrow$ & \textbf{PA-MPJPE} $\downarrow$ \\
\midrule
HaMeR~\citep{hamer} & 149.85 & 136.08 & 34.86 & 208.81 & 129.40 & 35.31 \\
WiLoR~\citep{wilor} & 131.34 & 110.01 & 34.50 & 213.25 & 128.11 & \textbf{34.36} \\
\textbf{Our Pipeline} & \textbf{87.00} & \textbf{61.03} & \textbf{34.36} & \textbf{109.82} & \textbf{52.31} & 34.60 \\
\bottomrule
\end{tabular*}}
\end{table}

\subsection{Statistical Analysis and Qualitative Showcase of Stage 1 Data}
\label{app:stage1_diversity}

This subsection supplements Section~\ref{sec:data_recipe} with frame-level and duration statistics, multi-level action and object taxonomy breakdowns, and long-tail concentration across semantic dimensions of the Stage 1 Internet corpus.

\paragraph{Frame Scale, Episode Duration, and Viewpoint Composition.}
Evaluated at 30 FPS, complete Stage 1 episodes total $9.206\text{B}$ frames, of which valid training frames after frame-level quality masking account for 58.66\%. The mean episode duration is 7.33\,s with a median bin of 3--5\,s, and sustained manipulation episodes lasting at least 5\,s and 10\,s account for 44.14\% and 20.74\%, respectively. Regarding viewpoint composition, third-person footage accounts for 28.32M episodes and 54,130.29\,h, representing 63.50\% of total duration and 67.64\% of episodes, whereas egocentric footage accounts for 13.55M episodes and 31,112.30\,h, or 36.50\% of duration and 32.36\% of episodes.

\begin{figure}[p]
\centering
\includegraphics[width=\textwidth,height=0.925\textheight,keepaspectratio]{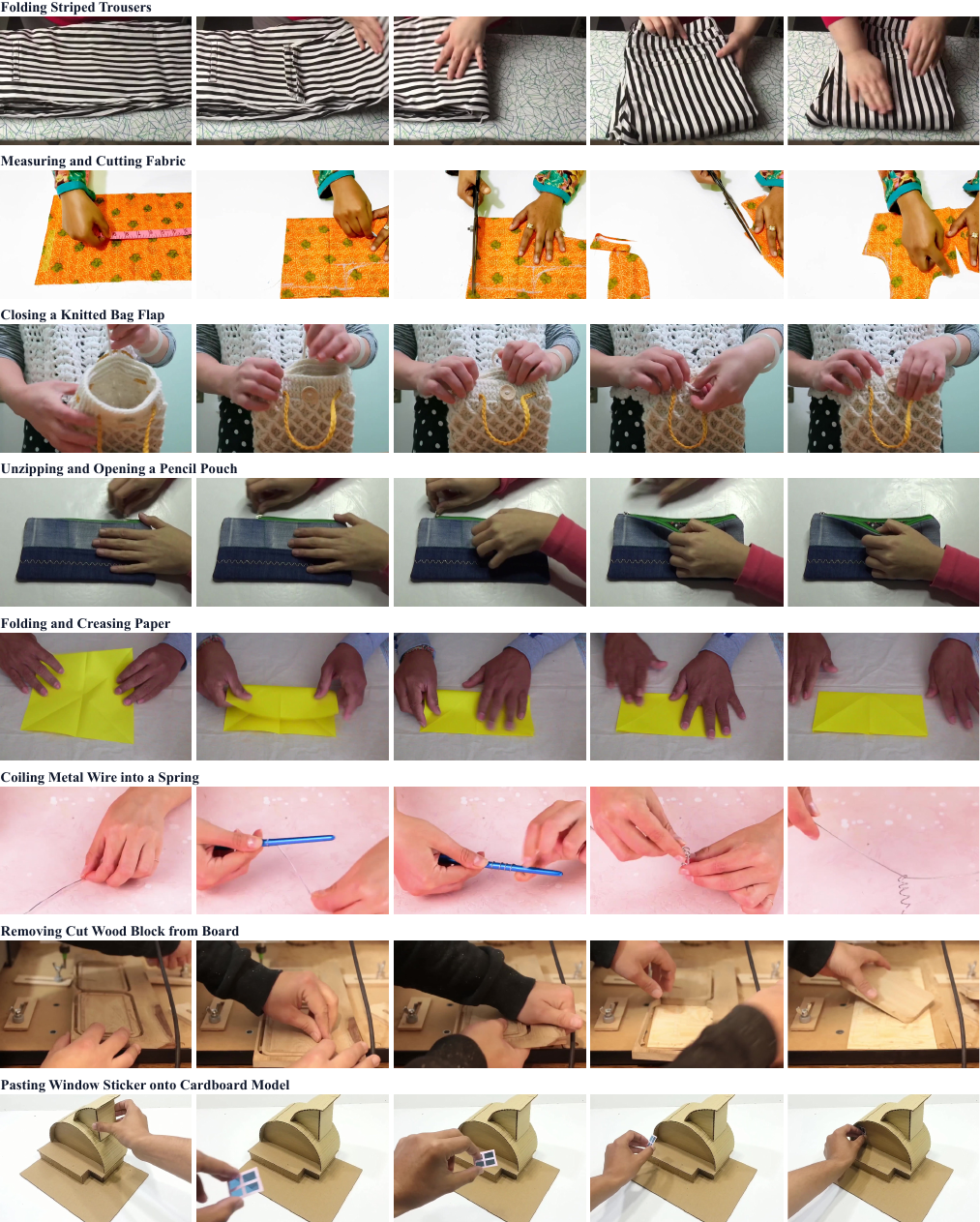}
\caption{Qualitative temporal frame sequences of representative manipulation tasks in the Stage 1 dataset (Part I).}
\label{fig:app_stage1_gallery}

\end{figure}

\begin{figure}[p]
\centering
\includegraphics[width=\textwidth,height=0.925\textheight,keepaspectratio]{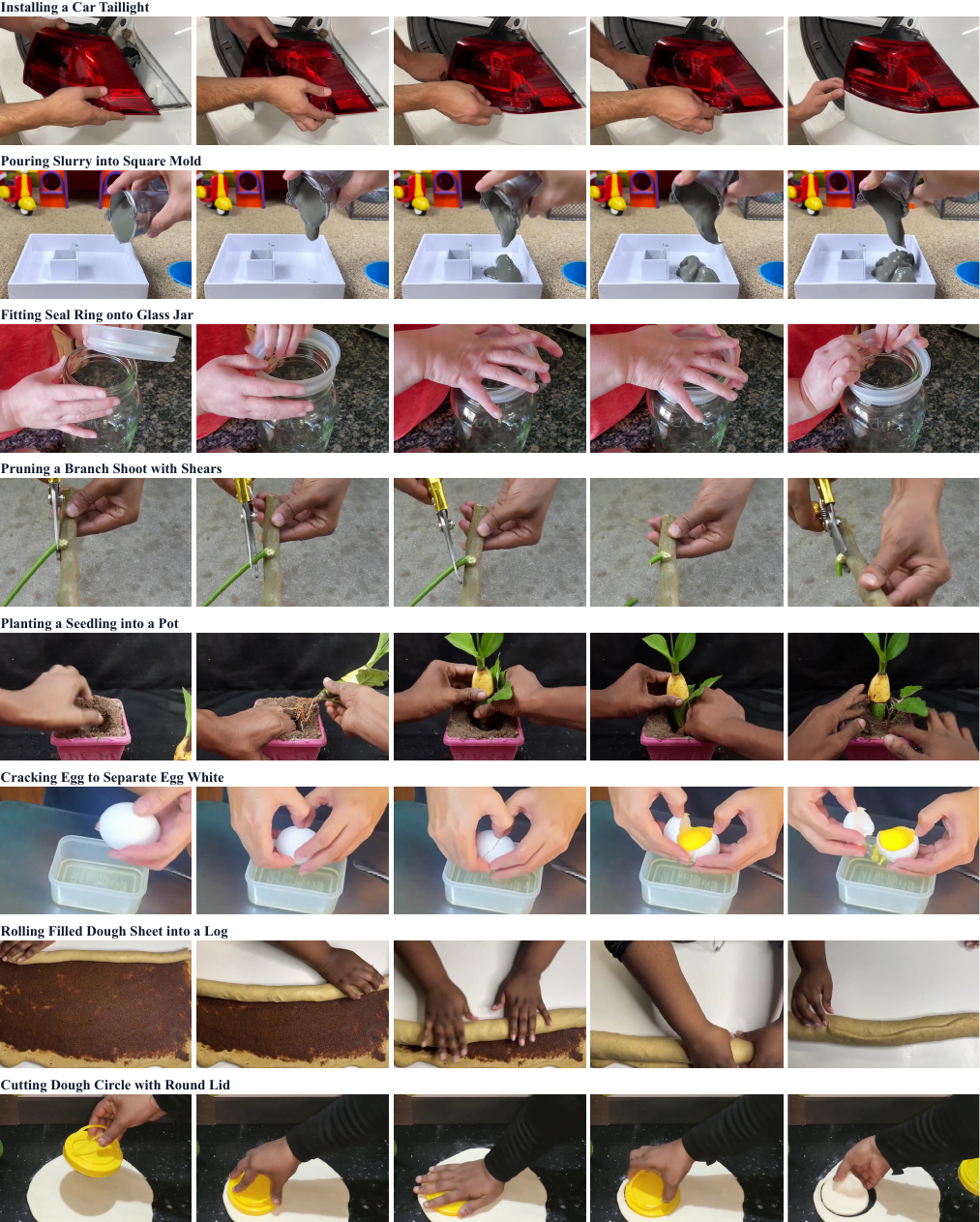}
\caption{Qualitative temporal frame sequences of representative manipulation tasks in the Stage 1 dataset (Part II).} \label{fig:app_stage1_gallery_2}

\end{figure}

\paragraph{Action, Object, and Scene Diversity.}
Top-$k$ duration concentration ratios across semantic dimensions are reported in Table~\ref{tab:stage1_topk}, with category coverage and leading durations summarized below:
\begin{itemize}
\setlength{\itemsep}{2pt}\setlength{\parskip}{0pt}\setlength{\topsep}{3pt}
\item \textbf{Fine-Grained and Broad Category Coverage}: At the fine-grained open-vocabulary level, the corpus encompasses 3,151 lemmatized action verbs, 5,767 phrasal action predicates, 9,617 primary object nouns, 2.84M attributed object phrases, and 299,361 fine-grained verb--noun interaction pairs. Grouping these concepts into 45 broad action categories and 166 named broad object categories yields 6,997 canonical ``action $\times$ object'' combinations with a 99.97\% retention rate from the candidate pool, while also covering all 5,169 merged Qwen multimodal clusters and 36 real-world scene categories. Within a uniform random sample of 20,000 English action descriptions, normalized unique instructions reach 19,304, corresponding to a 96.52\% instruction uniqueness rate spanning 4,574 distinct English keywords.
\item \textbf{Dominant Actions, Objects, and Scenes}: Among broad action categories, the largest cumulative durations belong to sewing/knitting at 7,472.5\,h, installing/assembling/fastening at 6,054.9\,h, adjusting/aligning/calibrating at 5,468.2\,h, cutting/trimming/sawing at 5,092.7\,h, placing/arranging at 3,396.7\,h, and folding/rolling at 3,108.7\,h. Leading broad object categories include fabric/cloth at 10,824.8\,h, writing/printing paper at 5,362.5\,h, assorted small items at 3,483.0\,h, thread/yarn/needles at 2,780.5\,h, hair-styling supplies at 2,389.7\,h, and vehicle components at 2,386.0\,h, while the most frequent fine-grained object nouns are \texttt{fabric}, \texttt{paper}, \texttt{part}, \texttt{strip}, \texttt{hair}, and \texttt{dough}. Major scene categories span kitchens at 11,173.1\,h, repair workshops at 1,972.1\,h, craft studios at 1,968.4\,h, sewing workshops at 1,290.8\,h, and woodworking shops at 1,095.4\,h.
\end{itemize}

\begin{table}[!htbp]
\centering
\caption{Top-$k$ full-clip duration share (\%) across semantic dimensions of the 85,242.59\,h Stage 1 Internet corpus.}
\label{tab:stage1_topk}

{\footnotesize
\setlength{\tabcolsep}{5pt}

\renewcommand{\arraystretch}{1.12}
\begin{tabular*}{\textwidth}{@{\extracolsep{\fill}} l ccccc @{}}
\toprule
\textbf{Semantic Dimension} & \textbf{Top-1 (\%)} & \textbf{Top-10 (\%)} & \textbf{Top-50 (\%)} & \textbf{Top-100 (\%)} & \textbf{Top-1000 (\%)} \\
\midrule
Broad Action Category & 8.77 & 50.19 & -- & -- & -- \\
Broad Object Category & 12.70 & 40.65 & 74.07 & 83.54 & -- \\
Action $\times$ Object & 5.32 & 14.94 & 31.23 & 41.19 & 75.67 \\
Manipulation Scene & 13.11 & 24.89 & -- & -- & -- \\
Qwen Merged Cluster & 3.95 & 14.98 & 29.60 & 39.56 & 81.95 \\
\bottomrule
\end{tabular*}}
\end{table}

\paragraph{Qualitative Episode Showcase.}
Figures~\ref{fig:app_stage1_gallery} and~\ref{fig:app_stage1_gallery_2} display qualitative temporal frame sequences illustrating diverse everyday manipulation tasks from the Stage 1 Internet corpus.

\subsection{Breakdown and Processing of Stage 2 Multi-Domain Datasets}
\label{app:stage2_details}

Table~\ref{tab:stage2_breakdown} reports effective durations before and after deduplication alongside domain sampling weights across all open-source sub-datasets in Stage 2 mid-training. For data curation, Ego4D~\citep{grauman2022ego4d}, EPIC-Kitchens~\citep{damen2022rescaling}, SSv2~\citep{goyal2017something}, and Ego-Exo4D~\citep{grauman2024egoexo4d} directly reuse the refined 3D-hand-annotated subsets curated by VITRA~\citep{vitra}; Lightwheel-Ego~\citep{lightwheelego2026} undergoes 3D hand pose reconstruction followed by multimodal near-duplicate filtering and diversity sampling; and all 29 heterogeneous real-robot sub-sources---spanning ABC~\citep{allshire2026abc}, AgiBotWorld~\citep{bu2025agibot}, MolmoAct~\citep{lee2025molmoact}, MolmoAct2~\citep{fang2026molmoact2}, Galaxea~\citep{jiang2025galaxea}, RoboCOIN~\citep{wu2025robocoin}, DROID~\citep{khazatsky2024droid}, RoboMIND~\citep{wu2024robomind}, and RoboDojo~\citep{chen2026robodojo}---together with InternData-A1~\citep{tian2025interndata} simulation trajectories sequentially undergo vision-control timestamp alignment, joint-jump and static-frame filtering, gripper and kinematic sanity checks, unified state-action slot mapping at native frame rates, and multimodal plus trajectory-similarity near-duplicate removal.

\begin{table}[!htbp]
\centering
\caption{Effective durations before and after deduplication and domain sampling weights across Stage 2 heterogeneous mid-training sub-datasets (accumulated over valid sampleable frames at native FPS; sub-items exhibit a $0.01\text{\,h}$ rounding difference).}
\label{tab:stage2_breakdown}

{\footnotesize
\setlength{\tabcolsep}{4pt}

\renewcommand{\arraystretch}{1.10}
\begin{tabular*}{\textwidth}{@{\extracolsep{\fill}} l l l r r r @{}}
\toprule
\textbf{Data Domain} & \textbf{Sub-Dataset (\# Sources)} & \textbf{Embodiment \& Observation} & \textbf{Raw (h)} & \textbf{Curated (h)} & \textbf{Mixture} \\
\midrule
Open-Source Ego & Lightwheel-Ego (4) & Egocentric human bimanual & 9,500.15 & 4,668.50 & 30\% \\
(4,952.55\,h) & Ego4D (2) & Egocentric daily activities & 207.85 & 207.85 & \\
& EPIC-Kitchens (1) & Egocentric kitchen manipulation & 35.72 & 35.72 & \\
& SSv2 (1) & Egocentric hand-object interaction & 24.82 & 24.82 & \\
& Ego-Exo4D (1) & Egocentric subset & 15.65 & 15.65 & \\
\midrule
Open-Source Real & ABC (2) & Bimanual robot (RealSense / ZED X) & 3,164.48 & 2,028.40 & 40\% \\
(3,205.12\,h, & AgiBotWorld (1) & Bimanual humanoid robot & 1,875.84 & 447.96 & \\
29 sub-sources) & MolmoAct2 (1) & Bimanual robot & 656.22 & 256.14 & \\
& Galaxea (1) & Bimanual mobile manipulator & 438.29 & 202.92 & \\
& RoboCOIN (13) & Multi-morphology robots & 332.52 & 119.01 & \\
& DROID (1) & Single-arm multi-scene robot & 211.22 & 119.76 & \\
& RoboMIND (6) & Single-/bimanual multi-embodiment & 60.14 & 19.93 & \\
& MolmoAct (1) & Single-arm robot & 26.56 & 6.81 & \\
& RoboDojo (3) & Tabletop bimanual (ARX X5 / PiPER) & 14.40 & 4.19 & \\
\midrule
Open-Source Sim & InternData-A1 (1) & Multi-task simulation trajectories & 3,497.91 & 694.59 & 20\% \\
\midrule
Stage 1 Replay & In-the-Wild Internet Corpus & Ego / Exo human hand manipulation & -- & -- & 10\% \\
\midrule
\textbf{Total} & Open-source subtotal / mixture & -- & \textbf{20,061.77} & \textbf{8,852.26} & \textbf{100\%} \\
\bottomrule
\end{tabular*}}
\end{table}

\subsection{Unified State-Action Space and Pretraining Configurations}
\label{app:training_details}

\paragraph{Unified State-Action Space and Missing-State Encoding.}
Following the end-effector pose representation designs in GR00T N1~\citep{bjorck2025gr00t} and Qwen-RobotManip~\citep{yuan2026qwenrobotmanip}, we adopt a continuous 6D rotation representation (Rotation6D)~\citep{zhou2019continuity} for robot end-effector orientations in the state vector to avoid Euler-angle singularities, while using compact 3D intra-chunk relative rotation deltas in the action vector; additionally, 20 dimensions are reserved at the end of the state vector for currently unused left and right MANO~\citep{romero2017mano} hand shape parameters $\beta$. This yields a 212-D unified state space $\mathbf{s}_t \in \mathbb{R}^{212}$ and a 192-D unified action space $\mathbf{a}_t \in \mathbb{R}^{192}$, whose full slot layout is listed in Table~\ref{tab:action_space}. For human-hand samples, the state $\mathbf{s}_t$ stores the absolute 6-DoF wrist pose---comprising 3D translation and 3D Euler angles---in the current camera frame $C_t$ together with 15 MANO joint Euler angles, distinct from the step-wise relative wrist pose deltas in the action slots. For state dimensions unsupported or missing on any given embodiment, the corresponding entries are zero-filled and concatenated with an identically sized 212-D binary state validity mask into a 424-D vector, which is projected by a three-layer MLP into a single state token fed into the DiT.

\begin{table}[!htbp]
\centering
\caption{Slot layout of Web-VLA's unified state space (212-D) and unified action space (192-D), using half-open intervals $[a, b)$.}
\label{tab:action_space}

{\footnotesize
\setlength{\tabcolsep}{3.5pt}
\renewcommand{\arraystretch}{1.12}
\begin{tabular*}{\textwidth}{@{\extracolsep{\fill}} l c c l @{}}
\toprule
\textbf{Physical Module} & \textbf{State Slots (212-D)} & \textbf{Action Slots (192-D)} & \textbf{Physical \& Control Semantics (State / Action)} \\
\midrule
Left \& Right Human Hands & $[0, 102)$ (102) & $[0, 102)$ (102) & \pbox{7.15cm}{51-D per hand: camera-frame abs.\ 6-DoF wrist pose (3D trans.\ + 3D Euler) / step-wise rel.\ delta, plus 45-D MANO 15-joint Euler angles} \\
Left \& Right Arm Joints & $[102, 116)$ (14) & $[102, 116)$ (14) & \pbox{7.15cm}{Up to 7-DoF per arm: current abs.\ joint angles / intra-chunk rel.\ joint radians} \\
Left \& Right End-Effectors & $[116, 134)$ (18) & $[116, 128)$ (12) & \pbox{7.15cm}{State: 9-D/arm (3D pos.\ + Rotation6D); Action: 6-D/arm (intra-chunk rel.\ 3D translation + 3D Euler angles)} \\
Left \& Right Parallel Grippers & $[134, 136)$ (2) & $[128, 130)$ (2) & \pbox{7.15cm}{Current abs.\ gripper aperture / target abs.\ gripper aperture} \\
Left \& Right Dexterous Hands & $[136, 180)$ (44) & $[130, 174)$ (44) & \pbox{7.15cm}{Up to 22-DoF per hand: current abs.\ joint angles / target joint commands} \\
Torso, Base \& Reserved & $[180, 192)$ (12) & $[174, 192)$ (18) & \pbox{7.15cm}{Waist/head (4-D), mobile base (6-D), and reserved expansion (State 2-D / Action 8-D)} \\
MANO Shape Parameters & $[192, 212)$ (20) & -- & \pbox{7.15cm}{Reserved left/right MANO shape $\beta$ (10-D per hand, currently unused)} \\
\bottomrule
\end{tabular*}}
\end{table}

\paragraph{Multi-View Visual Encoding and Per-Embodiment Normalization.}
Visual observations $\mathbf{o}_t$ natively support a variable number of camera views without fixed camera slots or zero-padding for missing views: each RGB view is resized to $224 \times 224$, encoded independently by the frozen SigLIP~\citep{zhai2023siglip} visual encoder into 256 visual tokens, and concatenated directly along the sequence dimension following the camera order specified in \texttt{Camera views} within the structured language prompt before entering PaliGemma-2; Stage 1 Internet videos provide a single view, whereas Stage 2 and Stage 3 robot platforms typically provide two to three views. To reconcile physical unit discrepancies across metric translations, radian rotations, joint angles, and gripper apertures, we apply per-embodiment z-score standardization without range clipping---setting the scale factor to $1$ whenever standard deviation $\le 10^{-6}$---independently across valid state and action dimensions grouped by embodiment and data source, while setting inactive slots to zero.

\paragraph{Trajectory-Aware Data Augmentation.}
Following VITRA~\citep{vitra}, during Stage 1 pretraining we apply a perspective homography $\mathcal{H}_t = \mathbf{K}'_t \mathbf{R}_{\text{aug}} \mathbf{K}_t^{-1}$ induced by random cropping and resizing with effective intrinsics $\mathbf{K}'_t$ and virtual camera rotation $\mathbf{R}_{\text{aug}}$ to the input image, apply the same 3D rotation $\mathbf{R}_{\text{aug}}$ to the 3D hand actions, and constrain the 2D projections of rotated future 3D hand points $\mathbf{R}_{\text{aug}}\,{}^{C_t}\mathbf{p}_{h, t+i}$ under $\mathbf{K}'_t$ to lie within the cropped viewport $\Omega'$:
\begin{equation}
\label{eq:traj_aug}
\Pi\!\left(\mathbf{K}'_t,\, \mathbf{R}_{\text{aug}}\,{}^{C_t}\mathbf{p}_{h, t+i}\right) \in \Omega', \quad i = 1, \dots, H.\end{equation}
This geometric warping is combined with random horizontal flipping---which mirrors 3D hand coordinates, swaps left and right hand slots, and inverts directional words in the prompt---alongside color jittering when prompts contain no color cues, and random state dropout with probability $0.1$.

\paragraph{Stage 1 and Stage 2 Optimization Hyperparameters and Training Budgets.}
Stage 1 Internet action pretraining and Stage 2 heterogeneous mid-training share the PaliGemma-2 3B vision-language backbone, the single DiT-Base diffusion action expert, and the AdamW optimizer, keeping the SigLIP visual encoder frozen throughout. Table~\ref{tab:training_hyperparams} summarizes key optimization hyperparameters, data augmentation settings, and total training budgets across the first two stages.

\begin{table}[!htbp]
\centering
\caption{Core hyperparameters and training budgets for Web-VLA Stage 1 Internet pretraining and Stage 2 heterogeneous mid-training. Total VLM token budgets are counted across visual tokens (256 per camera view) and structured prompt tokens.}
\label{tab:training_hyperparams}

{\footnotesize
\setlength{\tabcolsep}{5pt}
\renewcommand{\arraystretch}{1.07}
\begin{tabular*}{\textwidth}{@{\extracolsep{\fill}} l c c @{}}
\toprule
\textbf{Configuration} & \textbf{Stage 1 Internet Pretraining} & \textbf{Stage 2 Heterogeneous Mid-Training} \\
\midrule
Optimizer & AdamW & AdamW \\
Language Backbone Learning Rate & $1\times10^{-5}$ & $1\times10^{-5}$ \\
DiT Action Expert Learning Rate & $1\times10^{-4}$ & $1\times10^{-4}$ \\
Language Backbone LR Schedule & Frozen 0--5,000 steps, then constant & \cbox{Frozen 0--3,000 steps, linear warmup\\3,000--7,000 steps, then constant} \\
DiT Action Expert LR Schedule & Constant throughout & Linear warmup 0--4,000 steps, then constant \\
Global Batch Size & 4,096 & 2,048 \\
Total Training Budget (VLM Tokens) & $\sim$180B & $\sim$100B \\
Action Chunk Horizon $H$ & 16 & 16 \\
Total Diffusion Steps $K$ & 100 (cosine schedule) & 100 (cosine schedule) \\
Noise Samples per VLM Forward & 8 & 8 \\
Data Augmentation & \cbox{Trajectory-aware perspective crop,\\horizontal flip, and color jitter} & Disabled \\
State Dropout Probability & 0.1 & 0 (disabled) \\
SigLIP Visual Encoder & Frozen & Frozen \\
\bottomrule
\end{tabular*}}
\end{table}

Differences in learning-rate warmup and data augmentation between the two stages stem from their distinct initialization states and data modalities: in Stage 1, the DiT is randomly initialized, so freezing the language backbone for 5,000 steps allows rapid convergence at a constant learning rate; Stage 2 inherits Stage 1 weights while newly activating robot slots and interface embeddings, and therefore applies 4,000-step linear warmups to both the language backbone after its initial 3,000 frozen steps and the DiT from step 0 to smooth initial gradients and preserve pretrained priors. Moreover, because Stage 2 includes multi-view robot joint-space trajectories where monocular perspective homographies and horizontal flips violate joint-space kinematics and bimanual physical topology---and robot proprioceptive states originate from accurate encoder or simulator readings rather than noisy monocular 3D hand estimates---geometric and photometric image augmentations together with random state dropout are disabled throughout Stage 2.

\FloatBarrier
\subsection{Stage 3 Post-Training: Astra-Guided RSI and Clean Fine-Tuning}
\label{app:rsi_details}

This subsection supplements Section~\ref{sec:sft} with prototype-based three-level candidate tree construction, Astra-guided batch-parallel mixture search formalization, and two-stage post-training and closed-loop inference settings on RoboTwin 2.0.

\paragraph{Prototype Retrieval and Three-Level Candidate Tree.}
Given a target set of downstream tasks, we reuse the Qwen3-VL-Embedding-2B~\citep{qwen3vlembedding} encoder $\phi(\cdot)$ from Section~\ref{sec:preprocess} to compute the mean feature embedding across each downstream task $k$'s demonstration set $\mathcal{D}_k$ as its task prototype $\bar{\mathbf{e}}_k$, retrieving top-ranked samples by cosine similarity from the combined Stage 1 and Stage 2 corpus pool $\mathcal{D}_{\text{pool}}$ to form the candidate pool $\mathcal{P} = \bigcup_k \mathcal{P}_k$:
\begin{equation}
\label{eq:rsi_retrieval}
\bar{\mathbf{e}}_k = \frac{1}{|\mathcal{D}_k|} \sum_{x \in \mathcal{D}_k} \phi(x), \qquad
\mathcal{P}_k = \operatorname{TopK}_{u \in \mathcal{D}_{\text{pool}}} \cos\!\left(\phi(u),\, \bar{\mathbf{e}}_k\right).
\end{equation}
We organize $\mathcal{P}$ into a three-level taxonomy tree $\mathcal{T}$ whose leaves sort samples in descending order of cosine similarity: the top level $L_1$ separates human manipulation videos from robot trajectories; the second level $L_2$ subdivides human videos into egocentric versus third-person views and robot data into real-world versus simulation trajectories; and the third level $L_3$ indexes the retrieved subsets for individual downstream target tasks $k$.

\paragraph{Astra-Guided Batch-Parallel Top-Down Search.}
Under a fixed auxiliary data budget $B$ and a simplex leaf mixture vector $\mathbf{w}$ satisfying $\sum_{l \in \mathcal{L}(\mathcal{T})} w_l = 1$ and $w_l \ge 0$, each leaf deterministically selects the top-$n_l = \lfloor w_l B \rfloor$ highest-similarity prefix samples from its ranked list, so adjusting mixture weights simply extends or truncates similarity-ordered prefixes without random sampling variance. To avoid combinatorial explosion across all leaves simultaneously, the LLM agent Astra, denoted $\mathcal{A}$, conducts top-down batch-parallel search along $\mathcal{T}$ for $2$ rounds per level over $R_{\max} = 6$ rounds in total, fine-tuning and evaluating $M = 10$ candidate mixtures in parallel per round: Rounds 1--2 lock the $L_1$ human-vs.-robot ratio from coarse to fine while keeping lower levels uniform; Rounds 3--4 fix $L_1$ to optimize $L_2$ sub-domain ratios; and Rounds 5--6 fix $L_1, L_2$ to refine $L_3$ task-level weights. The round-$r$ update is expressed as:
\begin{equation}
\label{eq:rsi_update}
\mathcal{W}^{(r+1)} = \mathcal{A}\!\left(\mathcal{T},\; \left\{\left(\mathcal{W}^{(j)},\, \mathcal{S}^{(j)}\right)\right\}_{j=1}^{r}\right),
\end{equation}
where $\mathcal{W}^{(r)} = \{\mathbf{w}^{(r,m)}\}_{m=1}^{M}$ and $\mathcal{S}^{(r)} = \{s^{(r,m)}\}_{m=1}^{M}$ denote the parallel candidate mixtures and corresponding downstream validation success rates at round $r$, enabling Astra to synthesize intra-round comparisons with cross-round historical trends to converge toward high-gain data mixture neighborhoods.

\paragraph{Two-Stage RoboTwin 2.0 Post-Training and Inference Configurations.}
On RoboTwin 2.0, RSI conducts 10-way parallel mixture search for 6 rounds under a total auxiliary retrieval budget of $\text{\#\,Tasks} \times 400$ episodes. Once the mixture is locked, strictly following the RoboTwin 2.0 C2R leaderboard rule on final supervision sources, downstream post-training proceeds in two stages as detailed in Table~\ref{tab:stage3_hyperparams}: (1) a 16-GPU \textbf{multi-source pre-specialization} stage for 100,000 steps with global batch size $64$, co-training target demonstrations with the Astra-selected auxiliary mixture; and (2) an 8-GPU \textbf{target Clean fine-tuning} stage for 100,000 steps with global batch size $32$, trained exclusively on the $2{,}500$ target Clean demonstrations across $50$ tasks. Across both stages, all $3.17\text{B}$ model parameters, including the SigLIP visual encoder, are unfrozen using DeepSpeed ZeRO-2~\citep{rajbhandari2020zero} under a cosine learning-rate schedule with a 5,000-step linear warmup. The policy predicts $H = 50$-step action chunks---supervising 14-DoF bimanual joint slots for target robot trajectories, while supervising steps 1--16 in the 102-D hand action subspace and masking steps 17--50 when training on human clips---and executes $H_{\text{exec}} = 16$ steps per 20-step DDIM rollout with classifier-free guidance (CFG) scale $1.0$.

\begin{table}[!htbp]
\centering
\caption{Stage 3 post-training, batch-parallel RSI search, and closed-loop inference configurations on RoboTwin 2.0, detailing the 16-GPU multi-source pre-specialization stage and the subsequent 8-GPU 100k-step target Clean fine-tuning stage.}
\label{tab:stage3_hyperparams}

{\scriptsize
\setlength{\tabcolsep}{4.5pt}
\renewcommand{\arraystretch}{1.04}
\begin{tabular*}{\textwidth}{@{\extracolsep{\fill}} l c c @{}}
\toprule
\textbf{Configuration} & \textbf{Multi-Source Pre-Specialization (16 GPUs)} & \textbf{Target Clean Fine-Tuning (8 GPUs)} \\
\midrule
SigLIP Visual Encoder & Unfrozen (Full Fine-Tuning, 3.17B params) & Unfrozen (Full Fine-Tuning, 3.17B params) \\
VLM Backbone / DiT LR & $1 \times 10^{-5}$ / $1 \times 10^{-4}$ & $1 \times 10^{-5}$ / $1 \times 10^{-4}$ \\
LR Schedule \& Warmup & Cosine decay to $5 \times 10^{-7}$, 5k-step warmup & Cosine decay to $5 \times 10^{-7}$, 5k-step warmup \\
Optimizer \& Precision & \cbox{AdamW ($\beta=(0.9,0.95)$, wd $10^{-8}$, clip $1.0$),\\\texttt{bfloat16} + DeepSpeed ZeRO-2} & \cbox{AdamW ($\beta=(0.9,0.95)$, wd $10^{-8}$, clip $1.0$),\\\texttt{bfloat16} + DeepSpeed ZeRO-2} \\
Global Batch Size / Steps & 64 ($4 \times 16$ GPUs) / 100,000 & 32 ($4 \times 8$ GPUs) / 100,000 \\
Action Horizon $H$ / Denoising & \cbox{$H=50$ ($H_{\text{exec}}=16$; 102-D hand steps 17--50\\masked), 8 train noise samples / 20-step DDIM} & \cbox{$H=50$ ($H_{\text{exec}}=16$; 14-DoF robot joints),\\8 train noise samples / 20-step DDIM} \\
Auxiliary Retrieval Budget $B$ & $\text{\#\,Tasks} \times 400$ episodes & None ($2{,}500$ Clean target demos only, $B=0$) \\
Single-Run Train / Eval Hardware & $16 \times \text{A800-40GB}$ / $16 \times \text{L20}$ & $8 \times \text{A800-40GB}$ / $16 \times \text{L20}$ \\
RSI Search Parallelism \& Rounds & 10-way parallel, 6 rounds & N/A (final Clean fine-tuning stage) \\
\bottomrule
\end{tabular*}}
\end{table}

\FloatBarrier \subsection{Per-Task Results on the RoboTwin 2.0 Benchmark}
\label{app:robotwin_results}

Table~\ref{tab:robotwin_50tasks} reports complete per-task success rates across all 50 official tasks on the RoboTwin 2.0 benchmark under both the in-domain Clean (\textit{Clean $\rightarrow$ Clean}) and out-of-distribution Random (\textit{Clean $\rightarrow$ Random}) evaluation settings, following the exact protocol in Section~\ref{sec:sim_eval}. Alongside $\pi_{0.5}$~\citep{pi05} and SLA~\citep{sla} from Figure~\ref{fig:robotwin_c2r}, we additionally include official leaderboard baselines ABot-M0~\citep{yang2026abotm0} and OLA-Geo~\citep{robotwin2}, with all per-task baseline scores sourced from the official RoboTwin 2.0 leaderboard.

\begin{table}[!htb]
\centering
\caption{Per-task Clean and Random (C2R) success rates (\%) across all 50 official tasks and 50-task averages on RoboTwin 2.0.}
\label{tab:robotwin_50tasks}
\vspace{2pt}
{\footnotesize
\renewcommand{\arraystretch}{0.86}
\setlength{\tabcolsep}{3.5pt}
\begin{tabular*}{\textwidth}{@{\extracolsep{\fill}} l cc cc cc cc cc @{}}
\toprule
& \multicolumn{2}{c}{\textbf{ABot-M0}} & \multicolumn{2}{c}{\textbf{OLA-Geo}} & \multicolumn{2}{c}{\textbf{$\pi_{0.5}$}} & \multicolumn{2}{c}{\textbf{SLA}} & \multicolumn{2}{c}{\textbf{Web-VLA (Ours)}} \\
\cmidrule(lr){2-3}\cmidrule(lr){4-5}\cmidrule(lr){6-7}\cmidrule(lr){8-9}\cmidrule(l){10-11}
\textbf{Task Name} & Clean & Rand. & Clean & Rand. & Clean & Rand. & Clean & Rand. & Clean & Rand. \\
\midrule
Adjust Bottle & 99.0 & 49.0 & \textbf{100.0} & 44.0 & 99.0 & 77.0 & 99.0 & \textbf{99.0} & \textbf{100.0} & \textbf{99.0} \\
Beat Block Hammer & 72.0 & 33.0 & 80.0 & 12.0 & 93.0 & 23.0 & 83.0 & \textbf{68.0} & \textbf{94.0} & 55.0 \\
Blocks Ranking RGB & 61.0 & 23.0 & 81.0 & 29.0 & 72.0 & 44.0 & 94.0 & 90.0 & \textbf{99.0} & \textbf{96.0} \\
Blocks Ranking Size & 33.0 & 7.0 & 48.0 & 8.0 & 45.0 & 21.0 & 68.0 & 54.0 & \textbf{72.0} & \textbf{75.0} \\
Click Alarmclock & 0.0 & 21.0 & 99.0 & 58.0 & 65.0 & 50.0 & \textbf{100.0} & \textbf{96.0} & 43.0 & 50.0 \\
Click Bell & 5.0 & 11.0 & \textbf{100.0} & 57.0 & 31.0 & 35.0 & \textbf{100.0} & \textbf{93.0} & 63.0 & 59.0 \\
Dump Bin Bigbin & 89.0 & 68.0 & \textbf{98.0} & 80.0 & 92.0 & 84.0 & 97.0 & \textbf{85.0} & 94.0 & 80.0 \\
Grab Roller & \textbf{100.0} & 91.0 & \textbf{100.0} & 80.0 & 99.0 & 97.0 & \textbf{100.0} & \textbf{100.0} & \textbf{100.0} & 98.0 \\
Handover Block & 16.0 & 0.0 & 89.0 & 1.0 & 30.0 & 12.0 & \textbf{91.0} & 38.0 & 85.0 & \textbf{60.0} \\
Handover Mic & 90.0 & 22.0 & 99.0 & 8.0 & 98.0 & 6.0 & \textbf{100.0} & 94.0 & 99.0 & \textbf{97.0} \\
Hanging Mug & 7.0 & 4.0 & 19.0 & 6.0 & 17.0 & 14.0 & \textbf{41.0} & 31.0 & 38.0 & \textbf{42.0} \\
Lift Pot & 51.0 & 29.0 & 99.0 & 0.0 & 98.0 & 35.0 & \textbf{100.0} & \textbf{96.0} & 97.0 & 83.0 \\
Move Can Pot & 42.0 & 4.0 & 92.0 & 6.0 & 60.0 & 10.0 & \textbf{93.0} & \textbf{62.0} & 65.0 & 45.0 \\
Move Pillbottle Pad & 56.0 & 4.0 & 88.0 & 19.0 & 46.0 & 32.0 & 94.0 & \textbf{67.0} & \textbf{97.0} & 65.0 \\
Move Playingcard Away & 78.0 & 50.0 & 98.0 & 36.0 & 84.0 & 65.0 & \textbf{100.0} & \textbf{95.0} & 99.0 & 90.0 \\
Move Stapler Pad & 16.0 & 4.0 & 27.0 & 10.0 & 20.0 & 18.0 & 33.0 & 41.0 & \textbf{53.0} & \textbf{50.0} \\
Open Laptop & 68.0 & 64.0 & \textbf{97.0} & 49.0 & 93.0 & 68.0 & 96.0 & \textbf{94.0} & 91.0 & 85.0 \\
Open Microwave & 67.0 & 26.0 & \textbf{100.0} & 18.0 & 86.0 & \textbf{59.0} & 96.0 & \textbf{59.0} & 86.0 & 42.0 \\
Pick Diverse Bottles & 12.0 & 7.0 & \textbf{82.0} & 26.0 & 66.0 & 42.0 & 80.0 & 50.0 & 77.0 & \textbf{63.0} \\
Pick Dual Bottles & 28.0 & 19.0 & \textbf{97.0} & 25.0 & 72.0 & 57.0 & \textbf{97.0} & 55.0 & 84.0 & \textbf{70.0} \\
Place A2B Left & 56.0 & 26.0 & 79.0 & 29.0 & 71.0 & 49.0 & \textbf{97.0} & \textbf{89.0} & 94.0 & 86.0 \\
Place A2B Right & 41.0 & 22.0 & 71.0 & 24.0 & 68.0 & 39.0 & \textbf{92.0} & 80.0 & 91.0 & \textbf{85.0} \\
Place Bread Basket & 70.0 & 47.0 & 88.0 & 43.0 & 63.0 & 60.0 & 87.0 & 79.0 & \textbf{94.0} & \textbf{87.0} \\
Place Bread Skillet & 73.0 & 25.0 & \textbf{92.0} & 29.0 & 76.0 & 47.0 & 89.0 & 73.0 & 87.0 & \textbf{77.0} \\
Place Burger Fries & 93.0 & 55.0 & \textbf{100.0} & 60.0 & 82.0 & 86.0 & 98.0 & 96.0 & 99.0 & \textbf{97.0} \\
Place Can Basket & 38.0 & 13.0 & 79.0 & 6.0 & 56.0 & 10.0 & \textbf{80.0} & 57.0 & 72.0 & \textbf{64.0} \\
Place Cans Plasticbox & 56.0 & 36.0 & 98.0 & 14.0 & 31.0 & 73.0 & 96.0 & 40.0 & \textbf{100.0} & \textbf{96.0} \\
Place Container Plate & \textbf{100.0} & 62.0 & 98.0 & 68.0 & 92.0 & 72.0 & \textbf{100.0} & \textbf{98.0} & 99.0 & 90.0 \\
Place Dual Shoes & 28.0 & 15.0 & 66.0 & 6.0 & 70.0 & 45.0 & 61.0 & 41.0 & \textbf{95.0} & \textbf{84.0} \\
Place Empty Cup & 97.0 & 43.0 & 95.0 & 69.0 & 96.0 & 80.0 & 99.0 & 94.0 & \textbf{100.0} & \textbf{95.0} \\
Place Fan & 48.0 & 10.0 & 74.0 & 31.0 & 66.0 & 26.0 & 75.0 & 66.0 & \textbf{94.0} & \textbf{88.0} \\
Place Mouse Pad & 31.0 & 5.0 & 29.0 & 23.0 & 34.0 & 31.0 & \textbf{70.0} & 53.0 & 63.0 & \textbf{64.0} \\
Place Object Basket & 70.0 & 33.0 & \textbf{90.0} & 14.0 & 70.0 & 29.0 & 81.0 & 72.0 & 83.0 & \textbf{81.0} \\
Place Object Scale & 73.0 & 23.0 & 78.0 & 28.0 & 78.0 & 38.0 & 90.0 & 71.0 & \textbf{96.0} & \textbf{82.0} \\
Place Object Stand & 79.0 & 25.0 & \textbf{97.0} & 42.0 & 85.0 & 47.0 & 93.0 & 80.0 & \textbf{97.0} & \textbf{93.0} \\
Place Phone Stand & 33.0 & 26.0 & 83.0 & 29.0 & 65.0 & 37.0 & \textbf{88.0} & \textbf{84.0} & 79.0 & 82.0 \\
Place Shoe & 74.0 & 24.0 & 83.0 & 54.0 & 82.0 & 50.0 & 89.0 & 78.0 & \textbf{95.0} & \textbf{89.0} \\
Press Stapler & 78.0 & 52.0 & \textbf{98.0} & 41.0 & 79.0 & 63.0 & 85.0 & 65.0 & 94.0 & \textbf{74.0} \\
Put Bottles Dustbin & 46.0 & 26.0 & 77.0 & 45.0 & 78.0 & \textbf{50.0} & 71.0 & \textbf{50.0} & \textbf{79.0} & 34.0 \\
Put Object Cabinet & 41.0 & 22.0 & 49.0 & 14.0 & 39.0 & 22.0 & \textbf{73.0} & \textbf{66.0} & 44.0 & 40.0 \\
Rotate QRcode & 52.0 & 6.0 & \textbf{92.0} & 25.0 & 90.0 & 21.0 & 89.0 & \textbf{77.0} & 86.0 & 73.0 \\
Scan Object & 38.0 & 17.0 & 79.0 & 25.0 & 49.0 & 40.0 & 74.0 & 57.0 & \textbf{81.0} & \textbf{62.0} \\
Shake Bottle & 96.0 & 84.0 & \textbf{100.0} & 92.0 & \textbf{100.0} & \textbf{100.0} & \textbf{100.0} & \textbf{100.0} & \textbf{100.0} & 98.0 \\
Shake Bottle Horizontally & 97.0 & 85.0 & \textbf{100.0} & 90.0 & 99.0 & \textbf{100.0} & \textbf{100.0} & 99.0 & \textbf{100.0} & 99.0 \\
Stack Blocks Three & 39.0 & 10.0 & 76.0 & 7.0 & 77.0 & 25.0 & 41.0 & 27.0 & \textbf{94.0} & \textbf{97.0} \\
Stack Blocks Two & 82.0 & 42.0 & 95.0 & 50.0 & 91.0 & 43.0 & \textbf{100.0} & 86.0 & \textbf{100.0} & \textbf{100.0} \\
Stack Bowls Three & 76.0 & 44.0 & 82.0 & 53.0 & 81.0 & 52.0 & 83.0 & 62.0 & \textbf{88.0} & \textbf{80.0} \\
Stack Bowls Two & 92.0 & 65.0 & 96.0 & 74.0 & 94.0 & 70.0 & 97.0 & \textbf{96.0} & \textbf{100.0} & 92.0 \\
Stamp Seal & 45.0 & 19.0 & 68.0 & 8.0 & 53.0 & 21.0 & \textbf{77.0} & 52.0 & 69.0 & \textbf{66.0} \\
Turn Switch & 38.0 & 20.0 & 43.0 & 17.0 & 52.0 & 25.0 & \textbf{61.0} & \textbf{62.0} & 46.0 & 52.0 \\
\midrule
\textbf{50-Task Average (\%)} & 57.40 & 30.36 & 82.96 & 33.64 & 70.66 & 46.00 & \textbf{85.96} & 72.34 & 85.10 & \textbf{76.22} \\
\bottomrule
\end{tabular*}}
\end{table}

\FloatBarrier
\subsection{Real-World Hardware Setup and Task Specifications}
\label{app:real_setup}

\begin{figure}[!htb]
\centering
\includegraphics[width=0.92\textwidth]{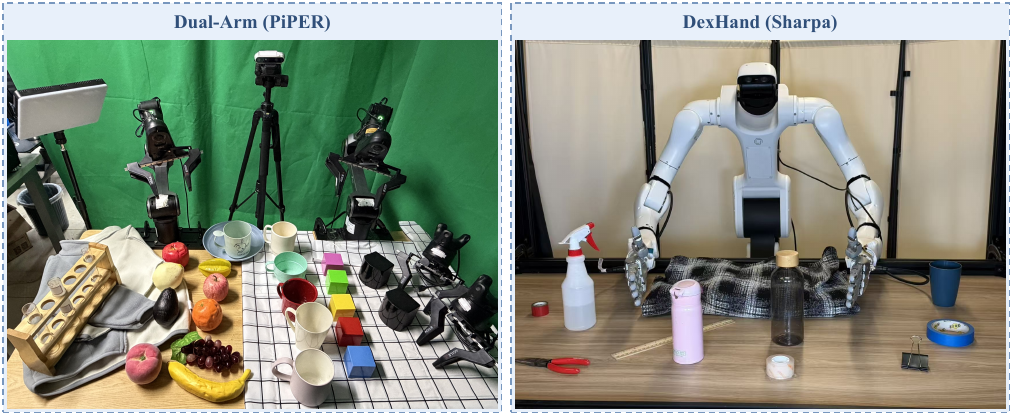}
\caption{Real-world hardware setups of the PiPER dual-arm parallel-gripper platform and the Sharpa (Dexmate Vega) bimanual dexterous-hand platform.}
\label{fig:app_real_setup}
\end{figure}

This section details the real-world experimental setups for our two bimanual platforms, PiPER and Sharpa (Dexmate Vega with Sharpa Wave hands). Table~\ref{tab:real_hardware} lists their hardware, camera, and control-interface specifications, while Table~\ref{tab:real_tasks} reports the number of ID teleoperated demonstrations and success criteria across all eight tasks. Policies on each platform are trained solely on ID demonstrations and evaluated under three single-factor OOD perturbations (unseen same-category objects, tabletop texture shifts, and lighting variations), with 20 independent trials per method and condition. Figure~\ref{fig:app_real_setup} illustrates the real-world hardware setup of both platforms.

\begin{table}[!htb]
\centering
\caption{Hardware, sensing, and control-interface specifications of the two real-world robotic platforms.}
\label{tab:real_hardware}
\vspace{2pt}
{\footnotesize
\setlength{\tabcolsep}{5pt}
\renewcommand{\arraystretch}{1.08}
\begin{tabular*}{\textwidth}{@{\extracolsep{\fill}} l l l @{}}
\toprule
\textbf{Specification} & \textbf{Dual-Arm (PiPER)} & \textbf{DexHand (Sharpa)} \\
\midrule
Robot Embodiment \& DoF & \pbox{5.9cm}{Two 6-DoF PiPER arms, each equipped with a parallel-jaw gripper} & \pbox{5.9cm}{Dexmate Vega (two 7-DoF arms) with Sharpa Wave hands (Wave-L-01/R-01, 22 active DoF each; 44 hand DoF total)} \\
\addlinespace[1pt]
Camera Layout & \pbox{5.9cm}{One external main camera and two wrist cameras} & \pbox{5.9cm}{One head-mounted stereo camera and two wrist cameras} \\
\addlinespace[1pt]
Control Rate \& Interface & \pbox{5.9cm}{30~Hz control: absolute arm joint targets from relative chunks and binary gripper commands} & \pbox{5.9cm}{30~Hz control: absolute arm joint targets from relative chunks and target hand joint positions} \\
\addlinespace[1pt]
Demonstration Collection & \pbox{5.9cm}{AgileX Pika Sense teleoperation (50~ID demos/task)} & \pbox{5.9cm}{Wuji Glove teleoperation (100~ID demos/task)} \\
\bottomrule
\end{tabular*}}
\end{table}

\begin{table}[!htb]
\centering
\caption{ID teleoperated demonstrations and evaluation success criteria for the eight real-world tasks.}
\label{tab:real_tasks}
\vspace{2pt}
{\footnotesize
\setlength{\tabcolsep}{4pt}
\renewcommand{\arraystretch}{1.06}
\begin{tabular*}{\textwidth}{@{\extracolsep{\fill}} l l c l @{}}
\toprule
\textbf{Platform} & \textbf{Task} & \textbf{ID Demos} & \textbf{Success Criterion} \\
\midrule
& Fold Cloth & 50 & \pbox{0.62\linewidth}{The robot folds both sleeves inward, then grasps the bottom hem and folds the lower half of the jacket upward so it stays folded.} \\
\addlinespace[1pt]
& Stack Blocks & 50 & \pbox{0.62\linewidth}{The left arm places one block inside the marked zone on the table, and the right arm stacks the second block stably on top of it.} \\
\addlinespace[1pt]
\raisebox{-0.50\normalbaselineskip}[0pt][0pt]{\textbf{PiPER}} & Place Mug & 50 & \pbox{0.62\linewidth}{The right arm grasps the mug and hands it over to the left arm, which places the mug upright on the plate.} \\
\addlinespace[1pt]
& Collect Fruit & 50 & \pbox{0.62\linewidth}{All target fruit items initially placed on the table are picked up and placed inside the basket.} \\
\addlinespace[1pt]
& Insert Tube & 50 & \pbox{0.62\linewidth}{The robot extracts the test tube from its starting slot and inserts it stably into the target hole on the opposite side of the rack.} \\
\midrule
& Spray Water & 100 & \pbox{0.62\linewidth}{The robot grasps the spray bottle securely and pulls the trigger so that water sprays toward the target area.} \\
\addlinespace[1pt]
\raisebox{-0.50\normalbaselineskip}[0pt][0pt]{\textbf{Sharpa}} & Fold Cloth & 100 & \pbox{0.62\linewidth}{The robot folds both sleeves inward, then grasps the bottom hem and folds the lower half of the garment upward so it stays folded.} \\
\addlinespace[1pt]
& Unscrew a Cap & 100 & \pbox{0.62\linewidth}{One hand stabilizes the bottle while the other unscrews the cap and lifts it clear of the bottle opening.} \\
\bottomrule
\end{tabular*}}
\end{table}

\end{document}